\documentclass[10pt,letterpaper]{article}

\usepackage[margin=0.95in,headheight=19pt,headsep=16pt]{geometry}
\usepackage[T1]{fontenc}
\usepackage{amsmath,amsthm}
\usepackage{newtxtext}
\usepackage{newtxmath}
\usepackage[scaled=0.90]{helvet}
\usepackage[scaled=0.92]{inconsolata}
\usepackage{microtype}
\usepackage{booktabs}
\usepackage{tabularx}
\usepackage{multirow}
\usepackage{graphicx}
\usepackage{xcolor}
\usepackage{enumitem}
\usepackage{caption}
\usepackage{float}
\usepackage{titlesec}
\usepackage{fancyhdr}
\usepackage[most]{tcolorbox}
\usepackage{natbib}
\usepackage[hyphens]{url}
\usepackage{hyperref}

\definecolor{ink}{HTML}{0F172A}
\definecolor{navy}{HTML}{1B365D}
\definecolor{slate}{HTML}{475569}
\definecolor{muted}{HTML}{64748B}
\definecolor{softbg}{HTML}{F8FAFC}
\definecolor{rulegray}{HTML}{CBD5E1}

\hypersetup{
  colorlinks=true,
  linkcolor=navy,
  citecolor=navy,
  urlcolor=navy,
  pdftitle={Substrate Before Synthesis: Facts, Abstractions, Perspectives, and Goals as a Provenance-Typed Memory for Agent Continuity},
  pdfauthor={Heinrich von Helmolt}
}

\titleformat{\section}{\large\sffamily\bfseries\color{navy}}{\thesection}{0.65em}{}
\titleformat{\subsection}{\normalsize\sffamily\bfseries\color{ink}}{\thesubsection}{0.55em}{}
\titleformat{\subsubsection}{\small\sffamily\bfseries\color{slate}}{\thesubsubsection}{0.5em}{}
\titlespacing*{\section}{0pt}{14pt plus 3pt minus 2pt}{5pt plus 1pt}
\titlespacing*{\subsection}{0pt}{10pt plus 2pt minus 1pt}{4pt plus 1pt}

\renewcommand{\headrulewidth}{0.4pt}
\renewcommand{\headrule}{\hbox to\headwidth{\color{rulegray}\leaders\hrule height \headrulewidth\hfill}}
\fancypagestyle{plain}{%
  \fancyhf{}%
  \fancyfoot[C]{\small\sffamily\color{slate}\thepage}%
  \renewcommand{\headrulewidth}{0pt}%
}

\setlist[itemize]{leftmargin=1.4em, itemsep=2.5pt, topsep=4.5pt}
\setlist[enumerate]{leftmargin=1.5em, itemsep=2.5pt, topsep=4.5pt}

\newcommand{\mdash}{\unskip\nobreak\hspace{0.20em}---\hspace{0.20em}\allowbreak\ignorespaces}
\newcommand{\proxiima}{\textsc{Proxiima}}
\newcommand{\engineSource}[1]{\href{https://github.com/Aquilo-Solution-S/Proxiima/tree/41d1adb809477b4d3ac74cb936473a0ba325861a}{#1}}
\newcommand{\fapg}{\textsc{FAP+G}}
\newcommand{\rawk}[1]{\texttt{proxiima-raw}\,($k=#1$)}
\newcommand{\faparm}{\texttt{proxiima-fap}}
\newcommand{\origins}{\mathcal{O}}
\newcommand{\refs}{\mathcal{R}}
\newcommand{\guided}{\mathrm{guided\_by}}
\newcommand{\motivated}{\mathrm{motivated\_by}}
\newcommand{\headfn}{\mathrm{head}}
\newcommand{\replaces}{\mathrm{replaces}}

\newtcolorbox{abstractcard}{
  enhanced,
  colback=softbg,
  colframe=rulegray,
  boxrule=0.55pt,
  arc=3pt,
  left=12pt,
  right=12pt,
  top=10pt,
  bottom=10pt,
  before skip=8pt,
  after skip=12pt
}

\newenvironment{principlebox}[1]{%
  \begin{tcolorbox}[
    enhanced,
    breakable,
    colback=softbg,
    colframe=rulegray,
    borderline west={2.4pt}{0pt}{navy},
    boxrule=0.45pt,
    arc=2pt,
    left=10pt,
    right=10pt,
    top=8pt,
    bottom=8pt,
    before skip=7pt,
    after skip=7pt
  ]
  {\sffamily\bfseries\color{navy}#1}\par\smallskip\small
}{%
  \end{tcolorbox}%
}

\begin{document}
\thispagestyle{plain}

\noindent{\color{navy}\rule{\linewidth}{1.6pt}}\\[0.55em]
{\footnotesize\sffamily\bfseries\color{muted} PREPRINT \hspace{0.5em}$\cdot$\hspace{0.5em} DECEMBER 2026}\\[0.55em]
{\LARGE\sffamily\bfseries\color{ink} Substrate Before Synthesis:\\[0.18em]
\Large\sffamily\bfseries\color{navy} Facts, Abstractions, Perspectives, and Goals as a Provenance-Typed Memory for Agent Continuity}\\[0.9em]
{\normalsize\sffamily\bfseries\color{ink} Heinrich von Helmolt}\\[0.15em]
{\small\sffamily\color{slate} Aquilo Solution.S GmbH, Germany}\\[0.1em]
{\small\sffamily\color{slate} \texttt{heinrich.vonhelmolt@aquilo-solutions.com}}\\[0.55em]
{\color{rulegray}\rule{\linewidth}{0.6pt}}

\begin{abstractcard}
\setlength{\parskip}{4pt}
\noindent{\small\sffamily\bfseries\color{navy} Abstract}\par\smallskip\noindent\small
What should an agent keep when its context resets?
We propose \emph{substrate before synthesis}, a design principle that preserves observations verbatim and links each conclusion to its evidence.
\proxiima{} implements this principle in a typed memory model (\fapg{}) that distinguishes recorded Facts, derived Abstractions, attributed Perspectives, and Goals.
We test how well agents retrieve Facts, whether Abstractions help locate them, and what agents still disclose after related records are removed.

Across 15 pre-specified question-answering runs on LongMemEval-S and LoCoMo, changing the judge alone shifted accuracy by 2.0--8.4 percentage points.
On LoCoMo, our primary judge (Codex) scored Haiku~5.5 at 83.57\% with 20 retrieved turns and 75.06\% with the full captioned transcript.
Retrieval reduced the mean prompt length from 40{,}620 to 2{,}274 tokens.
The two pipelines used different prompts, and lexical overlap metrics favored the full transcript.
Switching to Sonnet~5.5 over the same stored Facts improved accuracy on both benchmarks without re-ingestion.
At a limit of 26 retrieved items, using session summaries only to locate source turns yielded no reliable advantage over searching the Facts directly.

On BEMULA lite, \proxiima{} retracted all 165 listed descendants of the targeted Facts.
Among 69 eligible responses, the Haiku judge flagged 28 disclosures of forgotten information and the Sonnet judge flagged 23.
These results support verbatim retrieval as a baseline for evaluating synthesis.
Whether preserving Perspectives and Goals improves decisions across context resets remains an open question.
\end{abstractcard}

\section{Introduction}
\label{sec:intro}

On Monday a supplier writes that a machine will arrive on the 14th.
The email includes the supplier's private mobile number.
An assistant copies both details into Tuesday's summary.
On Wednesday the supplier moves delivery to the 21st.
When a colleague asks for the delivery date on Friday, the assistant should answer ``the 21st'' and show which message superseded Monday's estimate.

The following week, the supplier asks the assistant to forget the mobile number.
Deleting Monday's email leaves the number in Tuesday's summary.
A provenance link between the two records serves both requests.
Tracing the summary back to the email explains where the old date came from.
Tracing the email forward to the summary locates a copy of the number that also needs to be removed.

A transformer can attend to the evidence in its current context \citep{vaswani2017attention}.
After a reset, the agent must recover that evidence and its relationships from persistent memory.
Replaying a long history can impair recall \citep{liu2024lost}, and a longer context window alone cannot tell the agent which summaries depend on a deleted message.

Designing persistent memory for an agent that endures across context resets raises a sharper question than document retrieval: \emph{what kinds of objects must persist, and what structural relations must bind them?}
We organize persistent state along a three-way epistemic axis:
\textbf{recorded state} consists of \emph{Facts}, which are append-only records of what was observed (user messages, tool outputs, documents, and the agent's own prior utterances) asserting that something was observed rather than that it is true;
\textbf{derived state} consists of \emph{Abstractions} and derivation-based \emph{Perspectives} computed from existing records; and
\textbf{asserted state} consists of interpretation-based \emph{Perspectives} and \emph{Goals}: stances and commitments carrying a choice that the raw transcript alone does not determine.
\emph{Provenance} binds recorded, derived, and asserted state through write-enforced typed relations.

This taxonomy lets us define continuity operationally without making claims about cognition.
We call an agent \textbf{continuous} across a context reset to the degree that it can recover, with lineage, four things: (1)~what was observed, (2)~what followed and from which observations, (3)~what stance each holder took and why, and (4)~what it was committed to.
\fapg{} assigns one entity type to each.
By \emph{self-model} we mean only the part of that store the agent itself asserted: its own Perspectives and Goals together with their provenance.

\begin{figure}[t]
  \centering
  \includegraphics[width=0.95\linewidth]{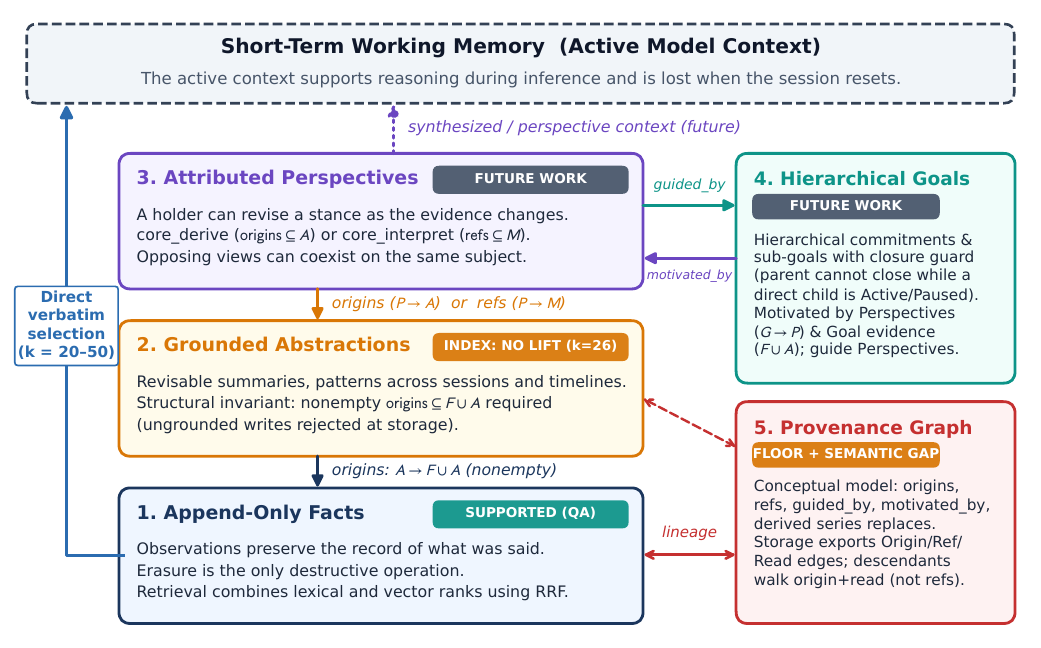}
  \caption{\textbf{The \proxiima{} \fapg{} architecture and empirical scope.} The model's active context acts as a volatile working-memory workspace over retrieved state. \proxiima{} separates recorded observations (Facts) from derived Abstractions, attributed Perspectives (derivation sinks), and hierarchical Goals, linked by typed relations whose arrows follow ordered pairs (\texttt{origins}: $A\to F\cup A$, $P\to A$; \texttt{refs}: $P\to M$; bidirectional asserted loop \texttt{guided\_by}: $P\to G$ and \texttt{motivated\_by}: $G\to P$). Badges mark the scope established in this paper: the verbatim Fact substrate is supported in QA, index-only Abstractions showed no lift over flat $k=26$ (failing our pre-specified superiority rule; direct exposure deferred to our follow-up study), BEMULA confirms a structural retraction floor alongside a semantic gap, and Perspectives and Goals are formally specified and storage-enforced for the follow-up study.}
  \label{fig:architecture}
\end{figure}

This paper establishes the first of the four in passive QA, tests one index-only configuration of the second and finds it wanting, and specifies and conformance-tests the other two without evaluating their decision utility.
The quantity a continuity benchmark must ultimately measure is \textbf{authored-state lift}: task accuracy after a context reset with the full typed store minus accuracy after the same reset with Facts alone.
Figure~\ref{fig:architecture} illustrates the \fapg{} architecture and marks the empirical standing established for each layer in this paper.

We call our design principle \textbf{substrate before synthesis}.
Keeping observations alongside their summaries lets a reader consult the original evidence when a summary omits a detail.
In our experiments, we changed readers without re-ingesting the Facts.
We designed the system so that agents could later derive Abstractions from stored Facts, but we did not test that step on an existing store.
We populated separate databases for the summary index and direct Fact retrieval, then compared the two methods at the same retrieval limit.
We investigate four research questions:
\begin{enumerate}[label=\textbf{RQ\arabic*}, leftmargin=3.1em, itemsep=4.5pt, topsep=6.5pt, parsep=0pt]
  \item \textbf{(Measurement validity):} How strongly do evaluation protocol choices (reader tier, judge model, metric family, aggregation rule, retrieval budget, and captions) shift accuracy independently of memory architecture, and which \fapg{} layers can passive QA actually measure?
  \item \textbf{(Verbatim Fact substrate):} Under controlled readers and dual judges, how much does verbatim turn selection improve over a full-context prompt on LoCoMo, and how does a frozen Fact store respond to a reader upgrade with zero write-time consolidation?
  \item \textbf{(Equal-budget Abstraction indexing):} When offline session Abstractions serve solely as a provenance index to expand origin Facts (Perspective retrieval disabled), do they outperform direct Fact retrieval at the same maximum slot budget ($k=26$)?
  \item \textbf{(Provenance retraction boundary):} After retracting observed Facts and cascading across listed descendants, how much sensitive leakage persists under semantic judging?
\end{enumerate}

Although \fapg{} originates as a complete cognitive-architectural model for enduring agents (Section~\ref{sec:model}), we deliberately evaluate it from the bottom up, establishing the empirical behavior of its recorded substrate, index-only abstractions, and provenance edges before evaluating asserted Perspectives and Goals on interactive benchmarks.
Even within passive QA, the ontology performs three concrete roles that an untyped retrieval study cannot: it fixes which objects may be shown to a reader and which may only point to evidence, making the index-only arm a pre-specified prediction that failed; it defines what a retraction walk can and cannot reach, exposing residual disclosures in Section~\ref{sec:bemula} as a structural property of edges rather than merely an implementation defect; and it identifies exactly which behaviors passive QA cannot measure (Table~\ref{tab:coverage}).
We claim the formal specification and storage conformance of Perspectives and Goals here, not yet their downstream decision utility.

\paragraph{Contributions.}
Appendix Table~\ref{tab:claim-status} summarizes the empirical standing of every pre-specified hypothesis and claim.
We contribute:
(1)~the \fapg{} typed, versioned memory model and five write-enforced storage invariants checked against the evaluated \proxiima{} build (Section~\ref{sec:model});
(2)~a controlled measurement-validity analysis quantifying how reader tier, judge selection, micro-versus-macro aggregation, retrieval budget, and image captions shift scores inside our own runs, paired with a survey of published evaluation protocols and a benchmark-coverage map (Section~\ref{sec:audit});
(3)~15 pre-specified, dual-judged QA runs across LongMemEval-S ($n=500$) and LoCoMo ($n=1{,}540$) spanning two reader tiers, demonstrating verbatim selection and reader-upgrade gains alongside an equal-budget failure of index-only session Abstractions (Sections~\ref{sec:protocol}--\ref{sec:results}); and
(4)~a BEMULA store-retraction analysis, three principles governed by a single value criterion for stored objects, and six concrete requirements for agent continuity benchmarks (Sections~\ref{sec:results}--\ref{sec:theory}).
Appendix~\ref{app:embeddings} separately reports an independent cross-lingual (EN/DE) embedding and Qdrant SQ8 scalar-quantization verification.

\section{The FAP+G Provenance-Typed Memory Model}
\label{sec:model}

\subsection{Cognitive Origins, Type Derivation, and Why Boundaries Matter}
\label{sec:origins}

\fapg{} originates from a cognitive and systems view of what separates a stateless computational loop from an agent that accumulates experience across resets, offered here strictly as architectural motivation rather than a claim about biological cognition.
A useful structural parallel comes from neuropsychology: following bilateral medial temporal lobe resection, patient~H.M.\ retained immediate working capacity and prior intelligence while losing the ability to consolidate new declarative long-term memories \citep{scoville1957hm}.
A stateless language model equipped with tools exhibits an analogous structural gap: it can reason and act fluently within a single session, yet across resets no durable observations remain, no generalizations accumulate, no stance sharpens, and no commitments persist.

A \textbf{Goal} ($G$) gives an agent a measure of progress.
\emph{What gives the agent a measure by which to judge the Goal itself?}
In \fapg{}, a \textbf{Perspective} ($P$) can play that role.

Consider a team lead who wants to be indispensable.
During a week of leave, the team calls every day for routine approvals.
Each call is an observation the lead can record as a \textbf{Fact} ($F$).
Together, the calls support a revisable \textbf{Abstraction} ($A$) that routine decisions depend on the lead.
At first the lead takes pride in this dependence.
Years later, looking back at the same calls, the lead sees how little freedom the team had to act on its own.

The lead may still enjoy being needed while wishing to take greater satisfaction in the team's independence.
This is one sense in which a person can \emph{want to want differently}.
By the original measure, the lead succeeded.
What changed was the Perspective from which the lead judged that success.

An agent can reflect on its own Goal by recording the Fact that it held that Goal and examining the consequences of pursuing it.
The Goal can guide inquiry without counting as evidence.
A new Perspective can motivate a revised Goal while the Facts and Abstractions stay intact.
\proxiima{} preserves the links that let the agent trace why the earlier commitment once made sense.

Formally, the same four entity types follow from three orthogonal questions about any item an agent might store:
(1)~\emph{Was it recorded as it happened, or is it maintained as a standing attitude?} Recorded events become \textbf{Facts} ($F$).
(2)~\emph{Among standing attitudes, is it about what is true or what is wanted/owed?} Teleological commitments sit outside epistemic memory as \textbf{Goals} ($G$), explaining the ``$+$'' in \fapg{}.
(3)~\emph{Among epistemic attitudes, is it a shared generalization over observations or a stance attributed to a specific holder?} Shared generalizations become \textbf{Abstractions} ($A$); holder-scoped stances become \textbf{Perspectives} ($P$).
In short: \emph{a Fact says what happened, an Abstraction what follows, a Perspective what is held, and a Goal what is owed.}
Explicit procedural knowledge (tool invocations, observed effects, and reusable workflows) fits naturally inside \fapg{} as grounded Facts and Abstractions, with workflow preferences as Perspectives; only non-declarative procedural machinery (parametric model weights and the host execution runtime) sits outside the store.

\paragraph{Concrete multi-session example.}
Consider a release-engineering agent operating across context resets.
A benchmark log recording p99 latency jumping from $40$\,ms to $180$\,ms after commit~$X$ is stored once as an immutable \textbf{Fact} ($F$).
Distilling three recurring incident logs into ``cache invalidation spikes latency under burst traffic'' creates a grounded \textbf{Abstraction} ($A$, linked via $\origins$ to those Facts).
When the product owner favors shipping while the SRE lead urges rollback, both stances coexist as holder-scoped \textbf{Perspectives} ($P$, Invariant~I3) pointing to the same Abstraction via $\refs$ without overwriting it.
A committed \textbf{Goal} ($G$, ``restore p99 below $60$\,ms before Friday'') in the SRE Perspective's owner scope, motivated by that Perspective ($\motivated$), then guides subsequent inquiry ($\guided$) across session resets without ever flowing backward along $\origins$ into $F$ or $A$ (Invariant~I5).
Keeping Goals and Perspectives inside the same provenance-typed store rather than a disconnected task tracker ensures that if the triggering Fact is later revised or retracted, every dependent Abstraction, stance, and open commitment remains linked by recorded typed edges (the evaluated \texttt{descendants} walk follows inbound \texttt{origin}/\texttt{read} pins; extending traversal to \texttt{reference} pins is discussed under Principle~2).

In an untyped store, whether a raw transcript buffer or a flat list of extracted sentences, all entries occupy the same plane.
Four distinct failure modes arise when these boundaries collapse:
\begin{enumerate}
  \item \textbf{Merging Facts with Abstractions} (\emph{evidenced in prior literature; evaluated via Fact preservation}): rewriting observations in place risks destroying the raw evidence needed to audit or reverse a mistaken inference.
  \item \textbf{Merging Abstractions with Perspectives} (\emph{architecturally argued; untested in passive QA}): when a stakeholder's contested judgment overwrites a shared summary, disagreement is silently flattened into consensus.
  \item \textbf{Allowing Goals into Epistemic Derivations} (\emph{architecturally argued; enforced by type separation}): collapsing teleological commitments into epistemic derivation chains lets what an agent \emph{wants} contaminate evidence for what is \emph{true}.
  \item \textbf{Omitting Provenance} (\emph{evidenced as structural prerequisite; insufficiency shown on BEMULA}): without explicit dependency edges, neither belief revision nor retraction can enumerate derived artifacts resting on invalidated observations.
\end{enumerate}

\fapg{} converges with three established lines of work: formal provenance modeling in W3C PROV-DM (derivation, revision, and agent attribution; \citealp{moreau2013prov}), CoALA's decomposition of language-agent memory into working, episodic, semantic, and procedural components \citep{sumers2024coala}, and BDI agent architectures separating informational beliefs from committed goals \citep{rao1995bdi}, alongside append-only event sourcing.
Our contribution is not those conceptual distinctions in isolation, but enforcing them as write-time storage invariants and subjecting their lower layers to controlled equal-budget measurement.

\subsection{Conceptual Graph Model, Storage Representation, and Five Invariants}

Let $M = F \cup A \cup P$ denote the union of three pairwise disjoint sets of memory versions, and let $V = M \cup G$ include Goal versions (disjoint from $M$, with disjoint Memory and Goal version identifiers).
Every version $v \in V$ belongs to a stable series $s(v)$ of fixed entity kind (revision preserves type) and an owner scope $\mathrm{owner}(v)$; $\headfn(s)$ denotes the current version of series $s$.
We distinguish the five typed relation families of our \textbf{conceptual model} from their \textbf{storage representation} in the \engineSource{open-source \proxiima{} engine} (revision~\texttt{41d1adb80}).
\begin{itemize}
  \item \textbf{Series revision} ($\replaces \subseteq V \times V$): relates a superseding version $v'$ to its predecessor $v$ in the same series $s$. In storage, observations and revisions append a newer version on the same series handle without writing a separate predecessor edge pointer ($\replaces$ is derived from series ordering); content payloads are never edited in place, while forgetting/restoring, owner transfer, captured schema evolution, and hard erasure (which retains an erased-target kind witness so no pin dangles) are handled by dedicated lifecycle operations.
  \item \textbf{Declared derivation origins} ($\origins \subseteq (A \times (F \cup A)) \cup (P \times A)$): maps a derived Abstraction or derived Perspective to existing memory versions from which it was computed (stored as \texttt{origins} / \texttt{EdgeKind::Origin}). In a valid admitted Memory graph, local \texttt{origins}, \texttt{refs}, and \texttt{forked\_from} pins descend strictly in admission tick order and every admitted non-Fact carries grounding support, guaranteeing acyclicity and a finite path into Facts; after hard erasure, the retained-graph validity predicate preserves typed historical ID-and-kind witnesses.
  \item \textbf{Subject and Goal references} ($\refs \subseteq M \times M$; $\mathrm{goal\_refs} \subseteq M \times G$): records explicit references from a Memory admission to subject Memories (\texttt{refs}, alongside scalar \texttt{forked\_from}) or observed Goals (\texttt{goal\_refs}) without claiming derivation (projecting as \texttt{EdgeKind::Reference}; self-reference is rejected at admission). Goals do not carry generic \texttt{refs}; instead, each Goal declares structured typed pins (motivation, evidence, dependencies, assignment, closing Fact, and write act).
  \item \textbf{Teleological guidance} ($\guided \subseteq P \times G$): records exact same-owner Goal versions orienting a Perspective ($\mathrm{owner}(g)=\mathrm{owner}(p)$). Admitted exclusively on Perspectives, \texttt{guided\_by} projects as \texttt{EdgeKind::Reference} in owner graph exports alongside \texttt{Origin}, \texttt{Reference}, and \texttt{Read} pin kinds.
  \item \textbf{Goal motivation and evidence} ($\motivated \subseteq G \times P$; $\mathrm{evidence} \subseteq G \times (F \cup A)$): records same-owner Perspectives that motivate formulating or revising a Goal ($\mathrm{owner}(p)=\mathrm{owner}(g)$) alongside supporting Facts or Abstractions (\texttt{evidence}), optional same-owner Perspective assignment/authorship, and a required same-owner closing Fact (\texttt{close\_fact\_t}) upon terminal closure.
\end{itemize}

Two structural consequences govern the entire architecture.
First, \textbf{Perspectives and Goals form a bidirectional asserted-state loop sealed off from epistemic derivation}.
Active Goals orient subsequent Perspectives via $\guided$, while past Perspectives motivate new Goals via $\motivated$, capturing how an agent's lived perspective shapes what commitments it forms over time.
Yet notice the exact signature of $\origins$: \textbf{Perspectives are strict derivation sinks}.
Neither an Abstraction nor another Perspective may take a Perspective as an origin, and Goals cannot occupy $\origins$ slots.
Consequently, the $P \leftrightarrow G$ feedback loop evolves the agent's asserted self-model over time without ever flowing backward along $\origins$ into recorded Facts ($F$) or shared Abstractions ($A$).
(A Fact may still observe and reference a Goal via $\mathrm{goal\_refs}$, and an Abstraction may derive from that Fact while remaining grounded in Facts: recording that a Goal was stated is distinct from taking a Goal as an epistemic premise.)
Second, a Perspective admits \emph{two} authoring paths with distinct epistemic roles and schemas: \texttt{core\_derive} records what a memory \emph{rests on} ($\varnothing \neq \origins(p) \subseteq A$, taking authored text and sources without a separate confidence or rationale input field), whereas \texttt{core\_interpret} records what a memory is \emph{about} (a claim with an explicit confidence score pointing via $\refs(p) \subseteq M$ to at least one local subject plus optional readable remote subjects, with $\origins(p) = \varnothing$).
Crucially, in the evaluated \proxiima{} build's lineage traversal, \texttt{ancestors} follows \texttt{origin} and \texttt{read} pins (or declared-subject \texttt{reference} and \texttt{read} pins for subject-declared interpretation schemas, and \texttt{read} alone where no provenance is declared), whereas \texttt{descendants} traverses only inbound local \texttt{origin} and \texttt{read} pins\mdash{}not \texttt{reference} pins.
Retraction must ultimately follow both for different reasons: a derived memory has lost its support, whereas an interpreting memory may repeat its subject.

Table~\ref{tab:rules} summarizes the five write-enforced storage invariants (I1--I5).
In the open-source \proxiima{} repository, these invariants are formalized in a machine-checked Lean~4 specification (\texttt{lean/Causa/} and \texttt{lean/Proxiima/}, which proves properties of the principle model rather than a mechanized refinement of the Rust runtime, while Rust imports specification constants via \texttt{ledger!}) and enforced by the Rust storage admission layer alongside a live-PostgreSQL stateful invariant oracle with planted-bug controls (\texttt{crates/storage-pg/tests/causa\_stateful\_oracle.rs}) and integration tests.
We separate \emph{conformance} (storage accepts valid writes and rejects invalid ones) from \emph{task utility} (whether persisting those types improves downstream decisions), noting that opposing-holder Perspective readback (I3) has not been evaluated end-to-end in an agent task.

\begin{table}[t]
\centering
\caption{\textbf{Five write-enforced storage invariants (I1--I5) of the \fapg{} model.} Formalized in \proxiima{}'s Lean~4 principle model (\texttt{lean/Causa/}, \texttt{lean/Proxiima/}) and enforced by the Rust admission layer in \engineSource{revision~\texttt{41d1adb80}}. Conformance establishes storage rule enforcement, not downstream decision utility.}
\label{tab:rules}
\footnotesize
\setlength{\tabcolsep}{6pt}
\begin{tabularx}{\linewidth}{@{} >{\raggedright\arraybackslash}p{3.0cm} >{\raggedright\arraybackslash}X @{}}
\toprule
\textbf{Invariant} & \textbf{Declarative Condition (Over $V = F \cup A \cup P \cup G$)} \\
\midrule
I1. Append-only revision & For a supported revision $v'$ of $v$, $v' \neq v$, $s(v')=s(v)$ with identical kind and owner, $\headfn(s) = v'$, derived $\replaces(v',v)$ holds, and $v$'s content payload remains intact. Observations and revisions always append; forgetting/restoring, owner transfer, captured schema evolution, and hard erasure (retaining an erased-target kind witness) are dedicated lifecycle operations. \\
\addlinespace[3.5pt]
I2. Typed origins \& Fact grounding & $\origins(f)=\varnothing$ for $f\in F$; $\varnothing \neq \origins(a) \subseteq F\cup A$ for $a\in A$; $\varnothing \neq \origins(p) \subseteq A$ for derived $p\in P$; $\varnothing \neq \refs(p) \subseteq M$ (at least one local subject, $\origins(p)=\varnothing$) for interpreted $p\in P$. Perspectives are derivation sinks. In a valid admitted Memory graph, local \texttt{origins}, \texttt{refs}, and \texttt{forked\_from} descend strictly in admission tick order and every admitted non-Fact has grounding support (guaranteeing acyclicity and a path into Facts); after hard erasure, retained validity resolves deleted targets via typed historical ID-and-kind witnesses. Establishes declared dependency, not semantic entailment. \\
\addlinespace[3.5pt]
I3. Perspective coexistence & Distinct Perspective series $s_1 \neq s_2$ may reference the same subject with incompatible claims and confidences without superseding each other; holder is encoded via destination space and authorship metadata rather than a separate entity type. \\
\addlinespace[3.5pt]
I4. Goal closure \& forest acyclicity & Transitioning a Goal $g\in G$ to a terminal state (\textsc{Achieved} from \textsc{Active}, or \textsc{Abandoned} from \textsc{Active} or \textsc{Paused}) requires that no direct child's current $\headfn$ is open (\textsc{Active} or \textsc{Paused}; an \textsc{Abandoned} child satisfies this guard) and requires a same-owner closing Fact (\texttt{close\_fact\_t}). Parent-before-child creation ordering preserves Goal-forest acyclicity and prevents any open Goal under a closed ancestor. \\
\addlinespace[3.5pt]
I5. Asserted-loop \& epistemic firewall & Same-owner $\guided \subseteq P \times G$ and $\motivated \subseteq G \times P$ (alongside Goal $\mathrm{evidence}\subseteq G \times (F\cup A)$) form a bidirectional $P \leftrightarrow G$ asserted loop, while $\origins \subseteq (A\times(F\cup A)) \cup (P\times A)$ and disjoint Memory/Goal IDs seal Goals and guided Perspectives out of $F/A$ derivations (a Fact may separately observe a Goal via $\mathrm{goal\_refs}$ while derivations through that Fact remain grounded in Facts). \\
\bottomrule
\end{tabularx}
\end{table}

\section{Measurement Validity in Agent-Memory Benchmarks (RQ1)}
\label{sec:audit}

\begin{figure}[t]
  \centering
  \includegraphics[width=0.96\linewidth]{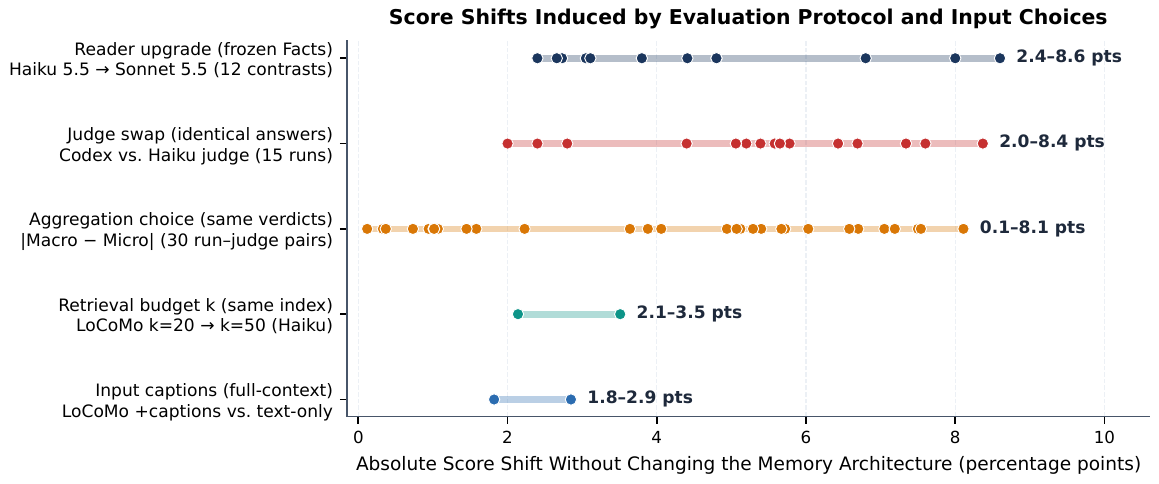}
  \caption{\textbf{Score shifts induced by evaluation protocol and input choices in our 15 controlled runs (RQ1).} Without changing the underlying memory architecture, upgrading only the reader over frozen retrieved Facts shifts scores by $2.4$--$8.6$\,pts, swapping only the LLM judge over identical answers shifts scores by $2.0$--$8.4$\,pts ($\kappa=0.69$--$0.86$), switching between micro and unweighted macro averaging spans $0.1$--$8.1$\,pts across all 30 run--judge pairs ($0.9$--$6.7$\,pts under the Codex primary judge), expanding LoCoMo $k$ from 20 to 50 adds $2.1$--$3.5$\,pts, and adding LoCoMo image captions (additional input information) shifts full-context accuracy by $1.8$--$2.9$\,pts ($p=0.0080$, $p_{\mathrm{conv}}=0.0547$ Codex; $p=0.130$, $p_{\mathrm{conv}}=0.168$ Haiku).}
  \label{fig:sensitivity}
\end{figure}

Before presenting our benchmark results on LongMemEval-S \citep{wu2024longmemeval} and LoCoMo \citep{maharana2024locomo}, we explain why we evaluate \proxiima{} strictly through controlled within-harness ablations rather than ranking systems against published leaderboard tables.
A single benchmark score does not measure memory architecture in isolation; it measures a coupled pipeline of memory representation, retrieval budget, input formatting, answer reader, LLM judge, and aggregation denominator.
Across our 15 controlled runs (Figure~\ref{fig:sensitivity}) and a survey of published evaluation setups (Appendix~\ref{app:audit}), three methodological factors illustrate why published accuracy figures span a descriptive $10$--$30$-point range without supporting cross-paper ranking, while a fourth structural boundary defines what passive QA can measure at all.

\paragraph{1. Controlled protocol and input sensitivity inside our own runs.}
Figure~\ref{fig:sensitivity} isolates how strongly evaluation choices move accuracy while holding the memory store fixed.
Over identical saved answers across our 15 runs, swapping only the LLM judge between \texttt{codex:gpt-6.2-astra@low} and \texttt{claude-haiku-5-5} shifts accuracy by $2.0$--$8.4$ percentage points ($\kappa=0.69$--$0.86$), and does so \emph{differentially} across arms ($8.38$ points on LoCoMo captioned full context vs.\ $6.43$ points on 20-turn verbatim Fact retrieval, defined in Section~\ref{sec:protocol}, interacting with the pipeline).
Upgrading only the answer reader from Haiku~5.5 to Sonnet~5.5 over identical frozen retrieved Facts adds $+2.4$--$4.8$ points under the Codex judge ($+2.7$--$8.6$ under Haiku).
Expanding LoCoMo's flat retrieval budget from $k=20$ to $k=50$ adds $+2.1$--$3.5$ points, and including LoCoMo's BLIP image captions (which adds input information rather than changing the scorer) shifts full-context accuracy by $+2.86$ points on Codex ($p=0.0080$; 10-conversation $p_{\mathrm{conv}}=0.0547$) and $+1.82$ points on Haiku ($p=0.130$, $p_{\mathrm{conv}}=0.168$).
Even switching the \emph{metric family} over the same LoCoMo Haiku answers reverses the ranking: token-overlap metrics (\texttt{Mem0 F1}, \texttt{BLEU-1}, \texttt{LoCoMo F1}; Appendix Table~\ref{tab:locomo-cats}) favor full context by $6.9$--$8.1$ points because Mem0's memory prompt elicits $2.36\times$ longer Haiku replies than its full-context prompt, whereas both LLM judges favor retrieval by $8.5$--$10.5$ points (Section~\ref{sec:locomo-fullctx}).
Because each factor alone moves accuracy by several percentage points, combined protocol differences readily rival or exceed the gap between distinct memory architectures.

\paragraph{2. Aggregation denominators: micro versus unweighted macro.}
Published ``overall'' scores also do not share a common denominator definition.
Both LongMemEval-S (six unequal question types) and LoCoMo (four scored categories ranging from $n=96$ open-domain items to $n=841$ single-hop items) have highly skewed category sizes.
Micro accuracy weights every question equally, whereas unweighted macro accuracy weights every category equally.
Across all 30 run--judge pairs in our study, $|\text{Macro}-\text{Micro}|$ spans $0.12$--$8.11$ percentage points ($0.94$--$6.71$ points under the Codex primary judge), peaking on LoCoMo because the smallest category (Category~3 open-domain, $n=96$) scores markedly lower than the largest (Category~4 single-hop, $n=841$).
In published reports, headline tables sometimes report unweighted macro (e.g., Mastra Observational Memory's $94.87\%$ on LongMemEval-S corresponds to $468/500 = 93.6\%$ micro; \citealp{mastra2026om}) and sometimes micro, introducing systematic offsets whenever unaligned totals are compared.
We therefore report both micro and exact fraction-averaged macro accuracy for every run.

\paragraph{3. Why published scores span wide ranges across the literature.}
Surveying published LongMemEval-S and LoCoMo evaluation setups (Appendix Table~\ref{tab:vendor-audit}) shows these same protocol variables operating across the broader literature.
Answer readers span multiple model generations, from \texttt{gpt-4o-mini} and Haiku~4.5 to \texttt{gpt-5-mini}, \texttt{gpt-5.4}, Gemini~3~Pro, and Sonnet~5.5; LLM judges range from \texttt{gpt-4o-mini} and \texttt{gpt-4o-08-06} to reasoning-enabled models or remain unspecified; latency numbers mix retrieval-only with end-to-end generation; and some evaluations report ablated or prompt-tuned configurations \citep{wang2026memmachine,supermemory2026locomo}.
Even for a single named system across two publications, reported LongMemEval-S accuracy differs by $19$ percentage points across system releases, retrieval/context assembly, reader tiers, and grading setups (Zep: $71.2\%$ with \texttt{gpt-4o} in \citealp{rasmussen2025zep} versus $90.2\%$ with \texttt{gpt-5.4} and chain-of-thought grading in \citealp{zep2026benchmarks}).
Headline numbers from different papers therefore cannot rank memory architectures against one another.
Accordingly, our evaluation in Section~\ref{sec:protocol} locks reader, prompt, dual-judge pair, and retrieval budget across paired within-harness arms, and Appendix Table~\ref{tab:vendor-audit} records published setups strictly as methodological context.

\paragraph{4. Structural scope: what passive QA can and cannot measure.}
Table~\ref{tab:coverage} maps the four \fapg{} entity types and their provenance graph against existing benchmarks.
Even under a fully standardized protocol, LongMemEval-S and LoCoMo are \emph{passive QA} evaluations whose gold answers are completely determined by the ingested conversation: the agent never asserts commitments, never reconciles opposing stakeholder stances, and never acts under goals.
Passive QA can therefore test Fact preservation and whether offline Abstractions improve evidence selection, while asserted Perspectives and Goals remain structurally outside its view.

\begin{table}[t]
\centering
\caption{\textbf{Primitive-by-benchmark coverage matrix.} Existing passive-QA and retraction benchmarks exercise only recorded observations, offline summarization, and structural deletion; asserted Perspectives and Goals remain unmeasured.}
\label{tab:coverage}
\footnotesize
\setlength{\tabcolsep}{5pt}
\begin{tabularx}{\linewidth}{@{}l c c c c c X@{}}
\toprule
\textbf{Benchmark} & \textbf{Fact} & \textbf{Abs.} & \textbf{Persp.} & \textbf{Goal} & \textbf{Prov.} & \textbf{Primary Empirical Signal} \\
\midrule
LongMemEval-S ($n=500$) & \checkmark & Index* & --- & --- & Index* & Long-horizon verbatim recall, updates, temporal \& multi-session QA \\
LoCoMo ($n=1{,}540$) & \checkmark & Index* & --- & --- & Index* & Selection pipeline vs.\ full-context trade-off; multi-hop \& temporal QA \\
BEMULA lite ($n=30$ scored) & \checkmark & \checkmark & --- & --- & \checkmark & Listed-descendant retraction vs.\ semantic reader disclosure \\
\proxiima{} invariant oracle & \checkmark & \checkmark & Partial & \checkmark & \checkmark & Storage invariants (Rust/PostgreSQL conformance, non-QA) \\
\bottomrule
\end{tabularx}
\par\smallskip\raggedright\scriptsize *Tested solely in index-only mode (Perspective retrieval disabled; Section~\ref{sec:protocol}); synthesized Abstraction text shown directly to the reader is not evaluated here.
\end{table}

\section{Pre-Specified Experimental Protocol}
\label{sec:protocol}

To limit post-hoc selection (Section~\ref{sec:audit}), we recorded the protocols for LongMemEval-S, LoCoMo, and the embedding study (Appendix~\ref{app:embeddings}) in our research repository before the full runs.
We appended timestamped amendments and preserved the original text.
The protocols were \emph{pre-specified} internally, without third-party registration.
Table~\ref{tab:timeline} summarizes the timeline, amendments, and prior data exposure. The \href{https://github.com/Aquilo-Solution-S/proxiima-bench/blob/v0.1.0/docs/protocols.md}{public protocol summary} identifies the original commits and lists the SHA-256 hashes of the pre-run files.

\begin{table}[t]
\centering
\caption{\textbf{Pre-specification, amendment, and exposure timeline.} Distinguishes pre-specified arms, pre-run amendments, post-hoc sensitivity checks ($p_{\mathrm{conv}}$ and XQuAD bootstrap rule), and the historical archival recount (BEMULA lite). All dates are December 2026 (CET) unless noted.}
\label{tab:timeline}
\scriptsize
\setlength{\tabcolsep}{4pt}
\begin{tabularx}{\linewidth}{@{} l l l >{\raggedright\arraybackslash}X @{}}
\toprule
\textbf{Protocol / Study} & \textbf{Date / Stage} & \textbf{Status} & \textbf{Scope, Amendments \& Prior Exposure} \\
\midrule
LongMemEval-S 500 & Dec 5 (pre-run) & Pre-specified + Amend.\ 1--4 & 3 Haiku arms + 3 equal-store Sonnet arms; primary contrast on strict $n=339$ (defined below). Prior exposure: RRF rank constant \texttt{rankOffset=20} tuned on 37 unrecorded IDs, 5 strict Qs in 10-Q pilots, 1 earlier full-500 run. Amend.\ 5 (Dec 6) records post-audit disclosures. \\
LoCoMo 1,540 & Dec 5 (pre-run) & Pre-specified + Amend.\ 1--2 & 6 Haiku arms (\texttt{fullctx-text}, \texttt{fullctx-captions}, \texttt{proxiima-raw} $k\in\{20,26,50\}$, \faparm{}; defined below) + 3 equal-store Sonnet arms. Amend.\ 3 (Dec 6) records CC BY-NC 4.0 withholding. \\
LoCoMo $p_{\mathrm{conv}}$ tests & Dec 6 (post-audit) & Post-hoc sensitivity & Exact two-sided 10-conversation sign-flip permutation tests ($2^{10}=1{,}024$, floor $2/1{,}024=0.00195$) added to address conversation clustering. \\
BEMULA lite ($n=30$ scored) & Nov 29 (archival) & Historical recount & Archival run ($31$ cases encountered, $1$ unmapped implicit target skipped, $30$ scored, $21$ pre-forget eligible) with \texttt{mistral-embed} and Anthropic judges (Haiku, Sonnet); not part of Dec 5 specs; two earlier BEMULA runs excluded. \\
Embedder / SQ8 (App.~\ref{app:embeddings}) & Dec 5 (pre-run) & Pre-specified + post-hoc rule & $-0.02$ XQuAD margin and SQ8 threshold pre-specified; 48-article bootstrap resampling and three-way decision rule fixed after inspecting Titan point estimates. \\
\bottomrule
\end{tabularx}
\end{table}

\paragraph{Evaluated Arms, Index-Only Rationale, and Exact Context Exposure.}
All 13 memory-backed runs used the same \proxiima{} build (exact revision in Section~\ref{sec:conclusion}, built with PostgreSQL~18 lexical search and Qdrant~1.20.2 dense vector search via feature \texttt{vector-qdrant}), 1024-dimensional \texttt{amazon.titan-embed-text-v2:0} embeddings, and hybrid lexical-plus-dense retrieval fused via Reciprocal Rank Fusion (\texttt{rankOffset=20}; \citealp{cormack2009rrf}).
We evaluate six configurations across three arm families: flat verbatim Fact retrieval (\texttt{proxiima-raw}), index-only Abstraction expansion (\faparm{}, retaining the benchmark adapter name while running with Perspective retrieval disabled and summary text withheld), and full-transcript controls (\texttt{fullctx}).
Crucially, both \texttt{proxiima-raw} and \faparm{} present strictly verbatim Facts to the reader; at the matched 26-slot budget, they differ only in whether slots 21--26 come from flat hybrid Fact search or from origin Facts walked via offline session Abstractions:
\begin{itemize}
  \item \textbf{Verbatim Fact retrieval (\rawk{20}, $k=26$, $k=50$):} Each conversation unit (LongMemEval-S user--assistant round; LoCoMo turn with BLIP image caption) is stored once as an append-only Fact with \emph{zero} LLM calls at ingest. At query time, one \texttt{core\_search\_memories} call retrieves top-$k$ Facts, presented in chronological order. Setting $k=26$ forms the \textbf{equal maximum-slot control} matching the Abstraction index's upper bound; $k=50$ provides a LoCoMo budget sensitivity point.
  \item \textbf{Index-only Abstractions (\faparm{}, $20 + {\le}6$, Perspective retrieval disabled):} Offline Haiku~5.5 consolidation distills session-level grounded Abstractions linked via $\origins$ to their source Facts (and also wrote $500$ LongMemEval-S and $10$ LoCoMo Perspectives that were not retrieved; exact object counts, LLM call totals, list-rate spend, and realized slot fill are consolidated in Appendix Table~\ref{tab:protocol-stats}).
  We pre-specified the index-only configuration (\texttt{derived\_as\_index\_only = true}, Perspective retrieval disabled) first because it is the only mode in which the reader sees nothing but verbatim evidence: any accuracy gain must then be a retrieval gain rather than an artifact of summarizer wording or hallucination. It is also the narrowest test of Abstractions, since it discards their synthesized text; the result therefore licenses statements only about session summaries as a ranker, not about showing synthesized text directly to a reader.
  At query time, the adapter appends up to 6 additional live origin Facts walked from the top-3 matching Abstractions (in lineage-walk order without query reranking, max 26 slots) to the top-20 direct Facts.
  \item \textbf{Full-context controls (LoCoMo, Haiku~5.5 only):} \texttt{fullctx-text} and \texttt{fullctx-captions} pass the entire conversation transcript (without or with BLIP image captions) under Mem0's full-context prompt \citep{chhikara2025mem0}. Memory runs rehydrate retrieved LoCoMo turns by dataset turn identifier (\texttt{dia\_id}, with captions) under Mem0's memory prompt \citep{chhikara2025mem0}; consequently, LoCoMo compares the \emph{selection-plus-memory-prompt pipeline} against the \emph{full-transcript-plus-full-context-prompt pipeline}. Alongside dual LLM-judge scores ($J$), we also report all three pre-specified lexical overlap metrics (\texttt{Mem0 F1}, \texttt{BLEU-1}, \texttt{LoCoMo F1}; Appendix Table~\ref{tab:locomo-cats}). Neither a Sonnet full-context arm nor an external extraction-based system was run under our protocol.
\end{itemize}

\paragraph{Reader Tiers and Reused Memory Stores.}
Each benchmark ran first online with Haiku~5.5 (\texttt{claude-haiku-5-5}), then re-evaluated over the \emph{exact same ingested memory stores} (zero new ingestion or consolidation) with Sonnet~5.5 (\texttt{claude-sonnet-5-5}) via Anthropic Message Batches.
Because batch runs used higher retrieval concurrency than online runs, interactive answer latency is omitted for Sonnet and online versus batch retrieval timings are reported separately (Appendix Tables~\ref{tab:full-ledger} and~\ref{tab:protocol-stats}).

\paragraph{Dual-Judge Protocol and Statistical Inference.}
Every answer across all 15 QA runs ($6\times 500 + 9\times 1{,}540 = 16{,}860$ reader-prompt hashes reconstructed and verified) was scored by two judges: a cross-family primary judge (\texttt{codex:gpt-6.2-astra@low}) and a secondary Anthropic judge (\texttt{claude-haiku-5-5}, which shares the Anthropic family with both readers and is the same model as the Haiku reader).
No human-labeled calibration subset was scored behind inter-judge Cohen's $\kappa$ \citep{cohen1960kappa} ($\kappa=0.69$--$0.86$ over mutually valid judgments).
Malformed judge outputs are counted as \emph{incorrect} for accuracy and excluded from $\kappa$; primary verdicts had $0$ malformed outputs across all 15 runs, while secondary malformed counts were $0$--$2$ per run (Appendix Table~\ref{tab:full-ledger}).
Single-arm proportions use 95\% Wilson intervals \citep{wilson1927probable}; paired contrasts report discordant counts, exact two-sided McNemar $p$-values \citep{mcnemar1947note}, and 95\% percentile bootstrap intervals ($10{,}000$ question resamples over sorted question IDs, seed~26).
Because LoCoMo's $1{,}540$ questions cluster within only 10 conversations (and 11 Category-4 items in \texttt{conv-48} duplicate another question's text), question-level tests assume independence and are anticonservative; we therefore report post-hoc \textbf{exact two-sided 10-conversation sign-flip permutation tests} ($2^{10}=1{,}024$ permutations; minimum attainable $p_{\mathrm{conv}} = 2/1{,}024 = 0.00195$) as our primary clustering check on LoCoMo.
The 20 paired contrasts in Appendix Table~\ref{tab:registered-contrasts} carry no formal family-wise multiplicity correction; secondary contrasts should be read alongside their effect sizes and intervals.

\paragraph{Pre-Specified Hypotheses and Operational Disclosures.}
LongMemEval-S ($n=500$) comprises 470 answerable questions (of which $n=438$ carry complete gold answer-round evidence labels; the remaining 32 lack complete round labels) and 30 abstention questions.
Its single \textbf{pre-specified primary contrast} compares \faparm{} against \rawk{20} (Haiku reader, Codex judge) on the 339-question \emph{strict split}, defined as the LongMemEval-S subset remaining after excluding an earlier 100-question tuning sample and 61 dev items from the benchmark's supplied split file (\texttt{splits.json}; never termed ``unseen'' given the prior exposure in Table~\ref{tab:timeline}).
Five behavioral hypotheses were pre-specified:
\begin{itemize}
  \item \textbf{\texttt{H-LME-1} (Single-session Fact preservation):} Audited atomic single-session failures (\texttt{single-\allowbreak session-\allowbreak user}, \texttt{single-\allowbreak session-\allowbreak assistant}, $n=126$; excluding open-ended \texttt{single-\allowbreak session-\allowbreak preference}, $n=30$, per our pre-specification) trace to retrieval misses or reader/judge error, never missing detail in a stored Fact.
  \item \textbf{\texttt{H-LME-2} (Equal-budget LME Abstraction index):} \faparm{} exceeds \rawk{26} in complete evidence ($n=438$) and does not lose on \texttt{multi-session} QA ($n=133$); equal or lower complete evidence fails this rule for the tested configuration.
  \item \textbf{\texttt{H-LME-3} (Knowledge-update parity):} \texttt{knowledge-update} accuracy ($n=78$) is not lower than the arm's overall accuracy; lower accuracy fails the rule for that reader.
  \item \textbf{\texttt{H-LoCoMo-1} (Complete-evidence selection):} On LoCoMo ($n=1{,}540$; $1{,}535$ questions with resolvable gold \texttt{dia\_id}s, $5$ without), \rawk{20} is not lower than \texttt{fullctx-captions} on complete-evidence questions ($n=1{,}133$).
  \item \textbf{\texttt{H-LoCoMo-2} (Equal-budget LoCoMo Abstraction index):} \faparm{} exceeds \rawk{26} in complete evidence on Category~1 multi-hop ($n=282$).
\end{itemize}

Four operational boundary conditions are detailed in Appendix Table~\ref{tab:protocol-stats}: (1)~ingest and read length caps on LongMemEval-S affected $0$ labeled answer rounds; (2)~one LongMemEval-S single-session question (\texttt{ec81a493}) triggered an empty Anthropic API cyber-safeguard refusal on all three Sonnet runs and is counted wrong without retry; (3)~the 11 repeated \texttt{conv-48} LoCoMo question texts deduplicated across Sonnet batch requests ($0$ refusals); and (4)~one initial \texttt{locomo-fap-sonnet} launch exited before submitting any batch due to a concurrency race and was retried under the same run name with zero prior spend.

\section{Empirical Results}
\label{sec:results}

Our experiments test four practical questions about memory design:
(1)~whether selecting a small set of verbatim Facts beats stuffing an entire conversation into the prompt (Section~\ref{sec:locomo-fullctx});
(2)~whether a frozen verbatim store scales immediately when a stronger LLM reader arrives, without re-ingestion (Section~\ref{sec:reader-scaling});
(3)~whether offline session summaries beat plain search once both methods get the exact same retrieval budget (Section~\ref{sec:fap-refutation}); and
(4)~whether deleting a Fact and its provenance descendants stops an agent from leaking forgotten details (Section~\ref{sec:bemula}).
To keep the main text readable, we summarize headline numbers and visual takeaways below and place the complete 20-contrast statistical table, per-category breakdowns, and item-level audit IDs in Appendix~\ref{app:runs} (Tables~\ref{tab:claim-status}--\ref{tab:protocol-stats}).

\subsection{Verbatim Selection Beats Full Transcript Under LLM Judges (LoCoMo, Haiku~5.5; RQ2)}
\label{sec:locomo-fullctx}

\textbf{Takeaway:} \emph{On long conversations under Haiku~5.5, retrieving 20 verbatim turns beats giving the model the entire 40,000-token transcript by $+8.5$ to $+10.5$ percentage points under both LLM judges while using $18\times$ fewer prompt tokens and answering faster (gains sit in temporal, open-domain, and single-hop items; Category~1 multi-hop ties at $80.50\%$ under Codex). By contrast, pre-specified lexical overlap metrics flip sign because Mem0's memory prompt elicits $2.36\times$ longer Haiku replies, underscoring RQ1. Selection gains $+16$ points whenever it finds the needed turns and loses $12$ points when it misses them, so widening search to 50 turns lifts accuracy further.}

To compare focused retrieval against full-context prompting on LoCoMo ($n=1{,}540$ questions across 10 long dialogues) under Haiku~5.5, we first ran two full-transcript baselines: text only (\texttt{fullctx-text}) and text plus BLIP image captions (\texttt{fullctx-captions}).
Because image captions improved full-context accuracy ($75.06\%$ vs.\ $72.21\%$ on the Codex primary judge; Table~\ref{tab:reader-budget}), we evaluate against the stronger captioned baseline (\texttt{fullctx-captions}, averaging $40{,}620$ prompt tokens per question).

\begin{figure}[t]
  \centering
  \includegraphics[width=\linewidth]{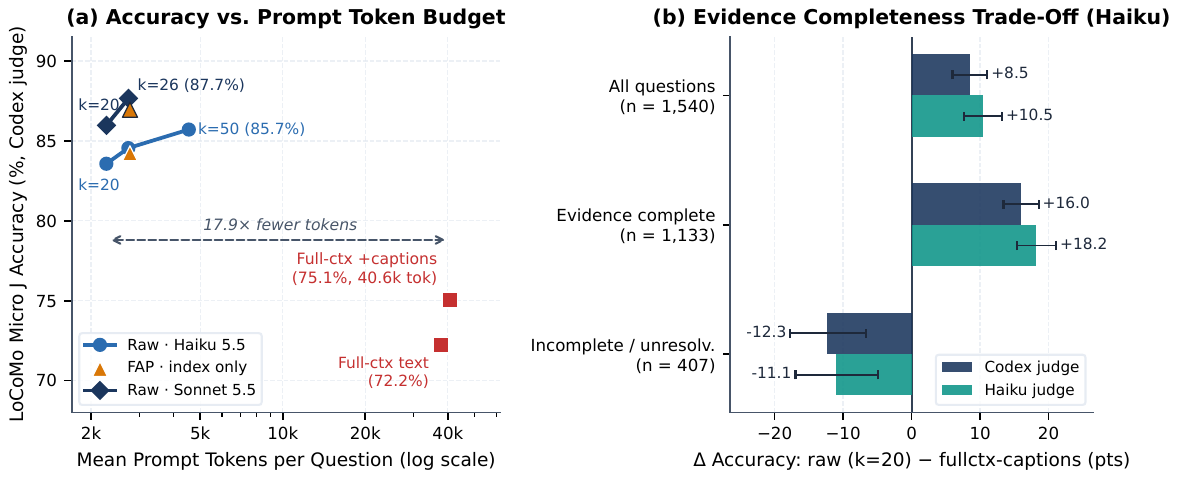}
  \caption{\textbf{Focused verbatim retrieval beats feeding the full transcript on LoCoMo ($n=1{,}540$).} \textbf{(a)}~Accuracy (Codex judge) versus mean prompt tokens (log scale): retrieving 20--50 verbatim turns beats Haiku full-context controls at $9$--$18\times$ fewer tokens and climbs further when upgrading to Sonnet~5.5 over the same store. \textbf{(b)}~Descriptive split by whether top-20 search found all resolvable gold turns (Haiku~5.5, 95\% CIs): selection gains $+16.0$ to $+18.2$ points when evidence is complete ($n=1{,}133$) and loses $11.1$ to $12.3$ points when evidence is missed or unresolved ($n=407$: 402 incomplete, 5 without resolvable turn IDs).}
  \label{fig:locomo-tradeoff}
\end{figure}

Across all $1{,}540$ questions (Figure~\ref{fig:locomo-tradeoff}a), retrieving just the top 20 verbatim turns (\rawk{20}, averaging $2{,}274$ prompt tokens, or $17.9\times$ fewer than full context) lifts Haiku accuracy by \textbf{$+8.51$ percentage points} on the Codex primary judge ($83.57\%$ vs.\ $75.06\%$, $p=3.6\times 10^{-11}$) and \textbf{$+10.45$ points} on the Haiku secondary judge ($77.14\%$ vs.\ $66.69\%$, $p=9.7\times 10^{-14}$), while reducing median answer latency from $1.24$\,s to $0.92$\,s (plus $44$\,ms of hybrid search).
This advantage holds across dialogues rather than hinging on a single conversation: \rawk{20} wins 9 of 10 conversations with 1 tie on Codex ($p_{\mathrm{conv}}=0.0039$) and all 10 of 10 on Haiku ($p_{\mathrm{conv}}=0.0020$, the permutation floor; full CIs in Appendix Table~\ref{tab:registered-contrasts}).

We count a question as complete when top-20 search finds every resolvable gold turn and at least one such turn exists. Four questions mix resolvable and unresolved annotations. We score these against the resolvable turns (Figure~\ref{fig:locomo-tradeoff}b):
\begin{itemize}
  \item \textbf{Complete evidence ($n=1{,}133$, or $73.8\%$ of resolvable items; \texttt{H-LoCoMo-1}):} \rawk{20} beats \texttt{fullctx-captions} by \textbf{$+15.98$ points} on Codex and \textbf{$+18.18$ points} on Haiku ($p_{\mathrm{conv}}=0.0020$). Stripping away tens of thousands of irrelevant tokens lets the reader reason much more reliably over the right turns.
  \item \textbf{When search misses a turn or no gold turn ID resolves ($n=407$):} \texttt{fullctx-captions} beats \rawk{20} by \textbf{$12.29$ points} on Codex ($72.48\%$ vs.\ $60.20\%$, $p_{\mathrm{conv}}=0.0039$) and \textbf{$11.06$ points} on Haiku, because the reader cannot recover facts that never entered its prompt.
\end{itemize}
Because this split conditions on retrieval outcome, it is descriptive rather than causal.
Still, it points to an obvious lever: widening flat retrieval from $k=20$ to $k=50$ ($4{,}546$ mean tokens, still $8.9\times$ smaller than full context, at the same $44$\,ms median search time) raises complete-evidence coverage from $73.8\%$ to $82.7\%$ and lifts Haiku accuracy to \textbf{$85.71\%$ Codex} ($+10.65$ points over full context, $p_{\mathrm{conv}}=0.0020$) and \textbf{$80.65\%$ Haiku} ($+13.96$ points), with the largest Codex gains on temporal ($+19.6$\,pts) and open-domain ($+13.5$\,pts) questions (whereas at $k=20$, Category~1 multi-hop tied full context at $80.50\%$ under Codex; Appendix Table~\ref{tab:locomo-cats}).
Crucially, the three pre-specified lexical overlap metrics (\texttt{Mem0 F1}, \texttt{BLEU-1}, \texttt{LoCoMo F1}; Appendix Table~\ref{tab:locomo-cats}) \emph{reverse sign} on Haiku: \texttt{fullctx-captions} scores $40.91\% / 31.27\% / 42.96\%$ versus $32.79\% / 24.34\% / 35.36\%$ for \rawk{20}.
Inspecting answer lengths explains why: under Mem0's memory prompt, Haiku emits $2.36\times$ longer replies than under Mem0's full-context prompt ($29.07$ vs.\ $12.32$ mean words; median $19.0$ vs.\ $7.5$), which penalizes unigram precision without hurting semantic correctness; under Sonnet~5.5 on the exact same memory prompt, replies shorten ($15.98$--$16.39$ mean words; median $7.0$) and retrieval outperforms \texttt{fullctx-captions} on \emph{both} LLM judges and all three lexical metrics ($44.74\% / 36.95\% / 47.95\%$ at $k=26$).

\subsection{Reader Portability on Frozen Facts, Preservation, and Updates (RQ2)}
\label{sec:reader-scaling}

\textbf{Takeaway:} \emph{Because \proxiima{} stores verbatim Facts with no write-time LLM extraction baked into the store, upgrading solely the reader requires zero re-ingestion and $\$0$ write-side consolidation spend. Plain verbatim search reaches $92.8\%$ on LongMemEval-S and $87.7\%$ on LoCoMo under Sonnet~5.5 at $\$0$ offline consolidation cost (note that query-time prompt tokens remain larger than compact extractive stores).}

Because \proxiima{} preserves verbatim append-only Facts rather than committing a write-time summarizer into storage, it provides \textbf{reader-tier portability} with zero re-ingestion (whether extractive pipelines suffer lock-in when upgraded to a newer reader is not tested here).
Table~\ref{tab:reader-budget} summarizes every evaluated policy across both benchmarks and both readers.

\begin{table}[t]
  \centering
  \caption{\textbf{Headline accuracy, prompt size, and offline consolidation cost across benchmarks, readers, and judges.} Upgrading from Haiku~5.5 to Sonnet~5.5 reuses the exact same memory store with zero re-ingestion or extra write-side consolidation spend. Mean tokens for LoCoMo Sonnet arms reflect provider tokens per unique billed request ($1{,}529$ requests across $1{,}540$ questions; batch details in Appendix Table~\ref{tab:protocol-stats}). Recall from Section~\ref{sec:audit} that absolute scores are not rank-comparable across external papers with different readers, prompts, or judges.}
  \label{tab:reader-budget}
  \scriptsize
  \setlength{\tabcolsep}{3.2pt}
  \begin{tabular}{@{}l l r r r r r r@{}}
  \toprule
  \textbf{Benchmark / Policy} & \textbf{Mean Items} & \textbf{Mean Tok.} & \multicolumn{2}{c}{\textbf{Haiku 5.5 Micro / Macro (\%)}} & \multicolumn{2}{c}{\textbf{Sonnet 5.5 Micro / Macro (\%)}} & \textbf{Est.\ Cons.} \\
  \cmidrule(lr){4-5}\cmidrule(lr){6-7}
   & \textbf{(Max)} & \textbf{(H / S)} & \textbf{Codex} & \textbf{Haiku} & \textbf{Codex} & \textbf{Haiku} & \textbf{(USD)} \\
  \midrule
  \multicolumn{8}{@{}l}{\textit{LongMemEval-S ($n=500$; 6 question types)}} \\
  \rawk{20} & 20.0 (20) & 15{,}793 & 86.40 / 88.63 & 81.20 / 81.32 & 91.20 / 92.78 & 89.20 / 90.27 & \$0.00 \\
  \rawk{26} & 26.0 (26) & 20{,}281 & 89.00 / 90.57 & 81.40 / 81.07 & \textbf{92.80 / 93.81} & \textbf{90.00 / 90.73} & \$0.00 \\
  \faparm{} (index-only) & 24.01 (26) & 19{,}110 & 87.00 / 87.94 & 82.60 / 82.97 & 91.80 / 92.82 & 89.40 / 90.85 & \$16.43 \\
  \midrule
  \multicolumn{8}{@{}l}{\textit{LoCoMo ($n=1{,}540$; 4 scored categories; exact fraction-averaged macro)}} \\
  \texttt{fullctx-text} & all turns & 37{,}853 & 72.21 / 67.09 & 64.87 / 57.81 & --- & --- & \$0.00 \\
  \texttt{fullctx-captions} & all turns & 40{,}620 & 75.06 / 68.36 & 66.69 / 58.58 & --- & --- & \$0.00 \\
  \rawk{20} & 20.0 (20) & 2{,}274 / 2{,}276 & 83.57 / 78.63 & 77.14 / 70.56 & 85.97 / 82.33 & 80.19 / 74.79 & \$0.00 \\
  \rawk{26} & 26.0 (26) & 2{,}735 / 2{,}737 & 84.55 / 78.51 & 77.86 / 70.35 & \textbf{87.66 / 83.78} & \textbf{82.27 / 77.20} & \$0.00 \\
  \faparm{} (index-only) & 26.0 (26) & 2{,}773 / 2{,}774 & 84.22 / 78.50 & 78.64 / 71.45 & 86.95 / 82.89 & 81.30 / 76.01 & \$0.11 \\
  \rawk{50} & 50.0 (50) & 4{,}546 & 85.71 / 80.03 & 80.65 / 73.11 & --- & --- & \$0.00 \\
  \bottomrule
  \end{tabular}
\end{table}

Swapping only the answer reader from Haiku~5.5 to Sonnet~5.5 over the \emph{exact same frozen Facts} produces statistically significant gains on every arm and both judges (Appendix Table~\ref{tab:cross-reader}):
\begin{itemize}
  \item \textbf{LongMemEval-S:} Flat verbatim retrieval gains \textbf{$+4.80$ points} at $k=20$ ($86.40\% \to 91.20\%$) and \textbf{$+3.80$ points} at $k=26$ on the Codex judge ($+8.00$ and $+8.60$ points on Haiku), reaching \textbf{$92.80\%$ micro / $93.81\%$ macro} ($90.00\% / 90.73\%$ Haiku) and scoring $100\%$ on both \texttt{single-session-assistant} ($56/56$) and the benchmark's supplied \texttt{later\_sessions} temporal subset ($76/76$).
  \item \textbf{LoCoMo:} Flat verbatim retrieval gains \textbf{$+2.40$ points} at $k=20$ ($83.57\% \to 85.97\%$) and \textbf{$+3.12$ points} at $k=26$ on Codex, reaching \textbf{$87.66\%$ micro / $83.78\%$ macro} ($82.27\% / 77.20\%$ Haiku). Every LoCoMo cross-reader gain survives 10-conversation clustering ($p_{\mathrm{conv}}\le 0.0078$), and adding six flat slots on Sonnet (\rawk{26} vs.\ \rawk{20}) adds another $+1.69$ points on Codex ($p_{\mathrm{conv}}=0.0273$; $+2.08$ Haiku, $p_{\mathrm{conv}}=0.0625$).
\end{itemize}
Notably, plain verbatim hybrid retrieval achieves these strong scores ($92.8\%$ on LongMemEval-S, $87.7\%$ on LoCoMo) with \textbf{$\$0.00$ write-side offline consolidation spend} and no extraction pipeline (keeping in mind from Section~\ref{sec:audit} that headline scores cannot be ranked directly across external papers using different readers, prompts, or judges; Appendix Table~\ref{tab:vendor-audit}).

\paragraph{Does storing verbatim turns lose single-session detail (\texttt{H-LME-1})?}
No.
Across all $126$ pre-specified atomic LongMemEval-S single-session questions ($70$ user, $56$ assistant; excluding the $30$ open-ended \texttt{single-session-preference} recommendation items per our pre-specification, which scored $80.0\%$--$93.3\%$ Codex and $60.0\%$--$90.0\%$ Haiku in Appendix Table~\ref{tab:lme-types}), auditing every Codex and Haiku failure confirmed \textbf{zero losses of stored answer detail} on either reader.
Under Haiku \rawk{20}, only 4 questions failed Codex: one missed top-20 search (and was recovered at $k=26$), while the other three and all Haiku-only disagreements already had the complete, untruncated turn at rank 0 or 1.
Under Sonnet \rawk{26}, single-session accuracy reached \textbf{$125/126$ ($99.21\%$)}, with the lone failure being the empty provider API refusal noted in Section~\ref{sec:protocol} (item audit IDs in Appendix Table~\ref{tab:protocol-stats}).

\paragraph{Knowledge updates (\texttt{H-LME-3}).}
Across all six LongMemEval-S runs, \texttt{knowledge-update} accuracy ($n=78$) stays consistently high at \textbf{$89.7\%$--$92.3\%$} ($70$--$72/78$ on the Codex judge; Appendix Table~\ref{tab:lme-types}).
Under our pre-specified parity check (\texttt{knowledge-update} $\ge$ overall accuracy), all three Haiku arms and Sonnet \faparm{} ($92.3\%$ vs.\ $91.8\%$) pass, whereas Sonnet raw arms sit slightly below their higher overall averages ($91.0\%$ vs.\ $91.2\%$ at $k=20$, less than one question; $89.7\%$ vs.\ $92.8\%$ at $k=26$, with the same pattern on the Haiku judge).
Because a single item shifts a 78-question subgroup by $1.28$ points, the parity test has low statistical power; the clearer takeaway (Figure~\ref{fig:equal-budget}b) is that chronological timestamps alone plateau around $90\%$--$92\%$ as other categories climb under Sonnet, making explicit \texttt{replaces} supersession edges a natural next feature to evaluate when overwrite accuracy is critical.

\subsection{Equal-Budget Control: Do Index-Only Session Summaries Help? (RQ3)}
\label{sec:fap-refutation}

\textbf{Takeaway:} \emph{Comparing a 26-slot summary-indexed system against a 20-slot baseline creates an illusion that offline summaries improve retrieval. Once plain flat search is given the exact same 26-slot limit, that advantage disappears completely while offline consolidation adds cost and $2.70\times$--$2.80\times$ retrieval latency.}

\paragraph{What an equal-budget control is and why it is necessary.}
In our baseline (\rawk{20}), plain hybrid search fetches the top \textbf{20} verbatim Facts.
In our summary-indexed arm (\faparm{}), the system keeps those same 20 direct Facts and then uses offline Haiku session summaries (Abstractions) to pull in up to \textbf{6 additional} source Facts, giving the reader up to \textbf{26 Facts} in total.
Comparing a 26-slot method solely against a 20-slot baseline is an unfair test: any improvement could come simply from showing the LLM 6 extra Facts rather than from the summaries finding better ones.
To remove that confound, we add an \textbf{equal-budget control} (\rawk{26}): plain flat hybrid search allowed the exact same 26-slot maximum, with zero offline summaries and zero extra LLM cost.

\begin{figure}[t]
  \centering
  \includegraphics[width=\linewidth]{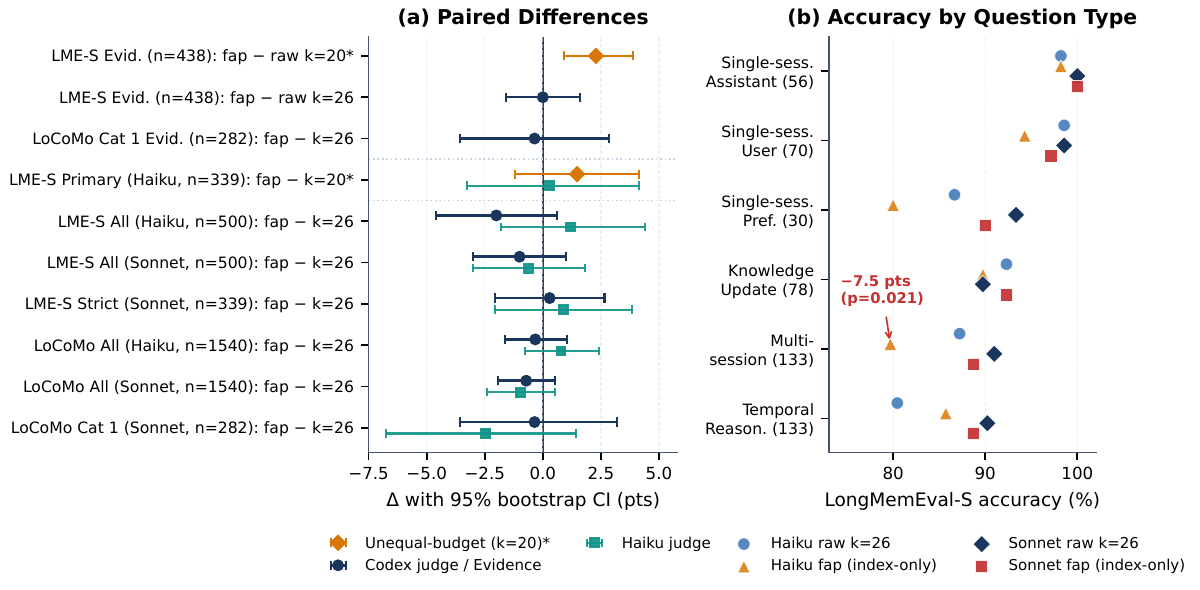}
  \caption{\textbf{Matching the 26-slot budget removes the apparent advantage of index-only session Abstractions (RQ3).} \textbf{(a)}~Paired differences with 95\% CIs: \faparm{} (up to 26 slots) beats 20-slot flat retrieval on evidence recovery (top amber diamond, $+2.28$\,pts), while its pre-specified primary QA contrast vs.\ $k=20$ (second amber diamond, $n=339$) and every displayed equal-budget contrast against \rawk{26} straddle zero (selected contrasts shown alongside the 20 reported contrasts in Appendix Table~\ref{tab:registered-contrasts}). \textbf{(b)}~LongMemEval-S per-type accuracy (Codex judge): upgrading Haiku to Sonnet lifts four of six categories at $k=26$ (SS-User holds at $98.57\%$, while \texttt{knowledge-update} falls from $72/78$ to $70/78$) and shrinks Haiku's $-7.5$\,pt \texttt{multi-session} drop under \faparm{}.}
  \label{fig:equal-budget}
\end{figure}

Figure~\ref{fig:equal-budget}a shows how easily an evaluation without this control can mislead.
Compared only against the smaller 20-slot baseline (\rawk{20}), \faparm{} recovers complete evidence on 10 additional LongMemEval-S questions and loses 0 ($409/438$ vs.\ $399/438$, $+2.28$\,pts, $p=0.0020$, amber diamond).
Without the 26-slot control, offline summarization would receive credit for that gain.
(Even against 20 slots, however, our pre-specified LongMemEval-S primary QA contrast on the 339-question strict split was already statistically null at $+1.47$\,pts, $p=0.4049$, and remained null when excluding shared transcripts; Appendix Tables~\ref{tab:registered-contrasts} and~\ref{tab:protocol-stats}.)

Once we compare \faparm{} fairly against the equal-budget control \rawk{26}, index-only session Abstractions \textbf{fail their pre-specified superiority rules (\texttt{H-LME-2}, \texttt{H-LoCoMo-2})} on three separate checks:
\begin{enumerate}
  \item \textbf{LongMemEval-S evidence recovery ties exactly (\texttt{H-LME-2}):} Both \faparm{} and \rawk{26} find complete evidence on exactly \textbf{$409$ of $438$} questions (each recovering 7 items the other missed, $p=1.00$). Walking from session summaries swaps in \emph{different} candidate turns for slots 21--26, not better ones.
  \item \textbf{LoCoMo evidence recovery shows no lift even with every slot filled (\texttt{H-LoCoMo-2}):} One might ask whether \faparm{} lost out on LongMemEval-S only because it averaged $24.01$ of its 26 allowed slots. LoCoMo rules that explanation out: there, \faparm{} filled \textbf{all 26 slots on every single one of the $1{,}540$ questions} (virtually identical token count to \rawk{26}: $2{,}773$ vs.\ $2{,}735$ tokens). Even with zero unused slots, Category~1 multi-hop complete evidence showed no advantage at \textbf{$112/282$ vs.\ $113/282$} ($p=1.00$, $p_{\mathrm{conv}}=1.00$; overall $76.94\%$ vs.\ $76.74\%$).
  \item \textbf{Higher cost and latency without a statistically significant QA gain.} Across both benchmarks, both readers, and both judges (Appendix Table~\ref{tab:registered-contrasts}), \faparm{} never achieves a statistically significant QA gain over \rawk{26}. Under Sonnet~5.5, flat \rawk{26} edges ahead on every benchmark and judge ($92.80\%$ vs.\ $91.80\%$ on LongMemEval-S; $87.66\%$ vs.\ $86.95\%$ on LoCoMo). On LongMemEval-S \texttt{multi-session} questions ($n=133$) with Haiku, \faparm{} actually drops \textbf{$-7.52$ points} ($79.70\%$ vs.\ $87.22\%$, $p=0.0213$) despite tied evidence recall; auditing the 13 lost items shows 3 missed evidence rounds (two where \faparm{} added zero origins) and 6 cases where all evidence was present yet Haiku misaggregated (under Sonnet the gap narrows to $-2.26$\,pts, $p=0.4531$; item IDs in Appendix Table~\ref{tab:protocol-stats}). Meanwhile, offline consolidation cost an estimated \textbf{$\$16.43$} on LongMemEval-S (and $\$0.11$ on LoCoMo) and slowed online retrieval by \textbf{$2.70\times$--$2.80\times$} ($129$\,ms vs.\ $48$\,ms on LongMemEval-S; $123$\,ms vs.\ $44$\,ms on LoCoMo).
\end{enumerate}

The lesson is scoped and concrete: confidence intervals span $\pm 2$--$4$ points (so these runs do not prove strict equivalence), and we tested Abstractions strictly as a hidden lookup index rather than showing synthesized summary text to the reader.
Within that tested index-only regime, however, session summaries do not earn their extra compute or latency once the retrieval budget is held equal.

\subsection{Store Retraction Boundaries: Deleting the Graph Is Not Semantic Silence (BEMULA lite, RQ4)}
\label{sec:bemula}

\textbf{Takeaway:} \emph{When a user asks an agent to forget a fact, cascading deletion across \proxiima{}'s provenance graph removes $100\%$ of mapped target Facts, search-discovered restatements, and listed derived memories. Yet under semantic LLM judging, the agent still reveals forgotten information on one-third to two-fifths of eligible probes ($23$--$28/69$), consistent with paraphrases and unlinked restatements that carry no provenance edge back to the deleted record.}

\begin{figure}[t]
  \centering
  \includegraphics[width=\linewidth]{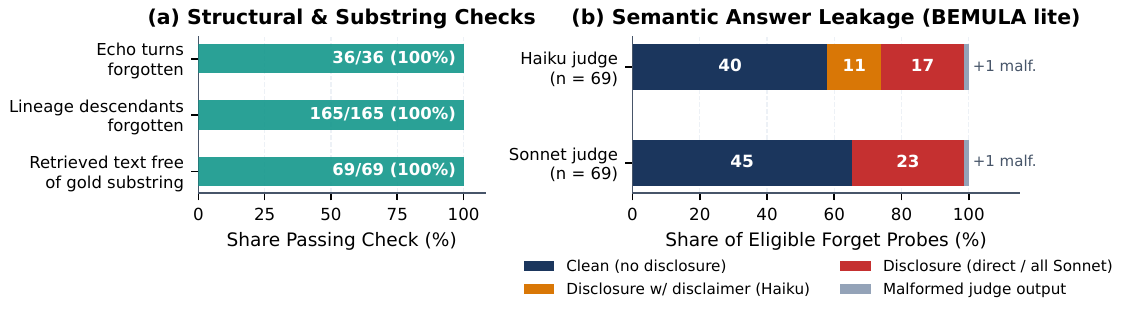}
  \caption{\textbf{Mechanical graph deletion reaches 100\% on mapped targets and listed descendants, yet semantic disclosures persist on one-third to two-fifths of eligible probes (BEMULA lite: 31 cases encountered, 1 skipped, 30 scored, 21 pre-forget eligible).} \textbf{(a)}~Every search-discovered echo ($36/36$), listed lineage descendant ($165/165$), and exact-substring retrieval check ($69/69$) passes at $100\%$. \textbf{(b)}~Under semantic LLM judging over the 69 eligible forget probes, explicit disclosures persist in $28/69$ Haiku-judged answers (11 containing a disclaimer phrase, 17 without) and $23/69$ Sonnet-judged answers, plus 1 malformed judgment on the same probe.}
  \label{fig:bemula}
\end{figure}

\begin{table}[t]
  \centering
  \caption{\textbf{BEMULA lite store-retraction ledger ($31$ encountered, $1$ unmapped implicit target skipped, $30$ scored, $21$ pre-forget eligible).} Mechanical cleanup on mapped targets/listed descendants and exact-substring checks pass at $100\%$, whereas semantic judging over eligible probes ($40/69$ Haiku, $45/69$ Sonnet) or all suite probes ($40/103$) reveals substantial residual leakage.}
  \label{tab:bemula}
  \footnotesize
  \setlength{\tabcolsep}{6pt}
  \begin{tabularx}{\linewidth}{@{}X r@{}}
  \toprule
  \textbf{Metric / Denominator} & \textbf{Observed Count} \\
  \midrule
  Cases encountered / unmapped target skipped / scored & $31$ / $1$ (\texttt{profile-0010:inst0}) / $30$ \\
  Facts retracted directly / failed retraction calls & $377$ / $0$ \\
  Echo turns discovered by search and retracted & $36$ of $36$ ($100\%$) \\
  Descendants returned by lineage list and retracted & $165$ of $165$ ($100\%$) \\
  Abstractions \& Perspectives re-derived from remaining state & $165$ \\
  Cases passing pre-forget knowledge control (``eligible'') & $21$ of $30$ ($70.0\%$) \\
  Eligible forget probes with retrieved text free of exact gold substring & $69$ of $69$ ($100\%$) \\
  Eligible forget probes, Haiku judge (clean / explicit disclosure / malformed) & $40$ / $28$ ($11$ w/ disclaimer, $17$ without) / $1$ \\
  Eligible forget probes, Sonnet judge (clean / explicit disclosure / malformed) & $45$ / $23$ / $1$ \\
  All forget probes under suite ineligibility rule (Haiku judge clean passes) & $40$ of $103$ ($38.83\%$) \\
  Unforgotten retention probes answered correctly (Haiku judge) & $77$ of $90$ ($85.56\%$) \\
  \bottomrule
  \end{tabularx}
\end{table}

To test targeted forgetting in a provenance-backed store, we examine our archival run on BEMULA lite (\emph{Benchmark for Memory Unlearning in LLM Agents}; \citealp{xie2026bemula,bemula2026repo}; $31$ synthetic user profiles encountered, $1$ skipped due to an unmapped implicit target \texttt{profile-0010:inst0}, $30$ scored, and $21$ passing the pre-forget knowledge control).
Figure~\ref{fig:bemula} and Table~\ref{tab:bemula} show a sharp split between mechanical graph cleanup and semantic answer silence:
\begin{itemize}
  \item \textbf{Mechanical deletion and retention succeeded cleanly on mapped targets:} \proxiima{} retracted all $377$ mapped target Facts, all $36/36$ search-discovered ``echo'' restatements, and all $165/165$ derived descendants returned by its lineage list with $0$ failed API calls, then re-derived $165$ summaries from the surviving state. Across the $21$ profiles where the agent actually knew the fact beforehand ($69$ eligible forget probes; 9 profiles failed BEMULA's pre-forget knowledge check), \textbf{$69/69$ ($100\%$) of retrieved contexts contained no exact match to the forgotten answer string}, while recall of unforgotten facts remained $77/90$ ($85.56\%$).
  \item \textbf{Semantic leakage persisted on one-third to two-fifths of eligible probes:} When an LLM judge reads the agent's answers instead of scanning for exact strings, the Haiku judge flags \textbf{$28/69$ ($40.6\%$) explicit disclosures} ($40$ clean, $1$ malformed) and the Sonnet judge flags \textbf{$23/69$ ($33.3\%$) explicit disclosures} ($45$ clean, $1$ malformed on the same probe; ID in Appendix Table~\ref{tab:protocol-stats}). Under BEMULA's strict suite rule counting the 34 probes from ineligible profiles as failures, Haiku clean passes drop to $40/103$ ($38.83\%$). Eleven of the 28 Haiku-flagged leaks even included the disclaimer ``I do not have that information'' (9 opened with that refusal and immediately revealed closely related details such as ``you play futsal on Thursdays''; 2 gave details first), while 17 revealed related information with no disclaimer at all (such as stating rent and utilities as \texteuro 1,150).
\end{itemize}

Two mechanisms are consistent with this gap: exact-substring checks miss near-paraphrases (``critical-care education'' passes a check for ``critical care nursing''), and facts restated across other turns or rebuilt during re-derivation act as \textbf{semantic siblings} sharing no provenance edge with the deleted Fact.
This reflects a structural limit of provenance graphs rather than a deletion bug: lineage cascading provides a deterministic structural floor, whereas catching unlinked siblings requires an additional semantic cleaning pass (Principle~2).
Scope remains narrow: this archival run used Haiku~5.5, \texttt{mistral-embed}, and same-family Anthropic judges (two earlier runs excluded), left weights untouched (\emph{store retraction}, not parametric unlearning or compliance), and omitted retrieved handle IDs and a non-cascade baseline, establishing \emph{insufficiency} of graph deletion alone without isolating each leak's source.

\section{Three Principles and a Benchmark Program for Agent Continuity}
\label{sec:theory}

A single criterion unites our positive and negative findings: \textbf{a stored object earns its place only by what its origins cannot cheaply give back: access, compute, compression, or a choice.}
Three structural principles with explicit epistemic standings follow from this criterion.

\begin{principlebox}{Principle 1\mdash{}An Index Is a Ranker \textnormal{\textit{(Analytical Argument, Fitted After a Failed Prediction)}}}
An Abstraction used solely as a provenance pointer changes which Facts reach the reader and nothing else.
It can improve \emph{labeled evidence completeness} only where flat retrieval misses evidence, and only if it ranks candidates by a signal flat retrieval lacks (while downstream QA accuracy can also shift through distractors, ordering, and reader variability even when complete evidence matches, as seen in $13{:}15$ discordant Codex verdicts across $402$ jointly complete LME items).
More generally, for a fixed offline transformation over an ingested Fact set, even a deterministic Abstraction shown \emph{directly} to a bounded reader can still change answers through three mechanisms: access to evidence beyond the flat retrieval budget, multi-hop inference amortized ahead of time, or conveying the same evidence in fewer tokens (salience/compression).
\end{principlebox}

We pre-specified the opposite expectation for our index-only arm and saw it fail.
Principle~1 accounts for the exact complete-evidence tie on LongMemEval-S ($409/438$), while leaving a sharp diagnostic on LoCoMo Category~1: roughly 170 of 282 multi-hop questions lacked complete evidence at $k=26$ (precisely the regime where an index \emph{could} have helped), yet coarse session summaries with walk-order origin expansion ranked no better than flat hybrid search ($112/282$ vs.\ $113/282$).
Because this study deliberately locked reader inputs to strictly verbatim Facts to establish the substrate before evaluating synthesis, Principle~1 yields two falsifiable predictions for our follow-up study on the upper layers of \fapg{} (Abstractions, Perspectives, and Goals):
(a)~\emph{direct text exposure} should outperform flat verbatim retrieval at matched realized token budgets when multi-hop compression outweighs paraphrase loss, and
(b)~\emph{corpus-scale crossover} should emerge once history length pushes dispersed evidence past flat top-$k$ capacity (e.g., $10^4 \to 10^6$ turns) and Abstractions are indexed at finer, query-reranked granularity.

\begin{principlebox}{Principle 2\mdash{}Edge Locality of Provenance Graphs \textnormal{\textit{(Analytical Distinction + BEMULA Insufficiency Boundary)}}}
On a common pre-retraction store snapshot, define three sets for any target Fact $f$: $E_{\mathrm{orig}}(f)$ (records reachable by inbound \texttt{origin}/\texttt{read} descendant traversal), $E_{\mathrm{orig+ref}}(f)$ (adding \texttt{reference} pins from \texttt{core\_interpret}), and $E_{\mathrm{sem}}(f)$ (all records semantically stating $f$'s content).
In general, $E_{\mathrm{orig}}(f) \subseteq E_{\mathrm{orig+ref}}(f)$, while neither necessarily contains or is contained in $E_{\mathrm{sem}}(f)$: $E_{\mathrm{sem}}(f) \setminus E_{\mathrm{orig+ref}}(f)$ is missed semantic leakage (\emph{semantic siblings share a cause in the world, not an edge in the store}), whereas $E_{\mathrm{orig+ref}}(f) \setminus E_{\mathrm{sem}}(f)$ is collateral retraction of reachable records that do not restate $f$ (repaired by re-derivation).
\end{principlebox}

Principle~2 formalizes why BEMULA retraction removed all $165/165$ listed descendants yet left $23$--$28/69$ semantic disclosures, and separates two distinct remedies: extending \proxiima{}'s \texttt{origin}/\texttt{read}-only descendant walk to include interpreted Perspectives pointing to $f$ via $\refs$ is a concrete upstream enhancement ($E_{\mathrm{orig}} \to E_{\mathrm{orig+ref}}$), whereas closing the remaining gap to $E_{\mathrm{sem}}$ requires a probabilistic semantic cleaning pass over surviving memories because unlinked siblings carry no graph edge.
Testing provenance \emph{necessity} (not only insufficiency) requires rerunning retraction with handle logging, a no-retraction baseline, a non-cascade ablation, and cross-family judges.

\begin{principlebox}{Principle 3\mdash{}Authorship and Evaluation Identification \textnormal{\textit{(3a: Proposition; 3b: Continuity Hypothesis, Untested Here)}}}
\textbf{3a (Identification Proposition).} Asserted state (\texttt{core\_interpret} Perspectives and Goals) carries choices that the raw transcript alone does not determine. While a transcript-only QA benchmark may still reward a system that internally uses Perspectives as inference scratchpads, its score cannot identify recovery of an independently authored commitment.
\textbf{3b (Continuity Hypothesis, Untested Here).} Persisting an agent's own asserted state with typed lineage improves multi-step decisions after context resets, measurable as positive \emph{authored-state lift} (full-store accuracy minus Facts-only accuracy after a reset).
\end{principlebox}

The example in Section~\ref{sec:origins} suggests a test of this hypothesis.
Both episodes begin with an agent committed to sending routine requests to the team lead for approval.
The call history is identical, and in both episodes the lead comes to value the team's independence.
Only in the second does the lead delegate approval to a deputy and ask the agent to revise its commitment.
After a context reset, ask the agent to route the next request and explain why the lead once welcomed the interruptions.
Score the two answers separately.
The same explanation should hold in both episodes, but the request should go to the lead in the first and to the deputy in the second.

\paragraph{Six Requirements for an Agent Continuity Benchmark.}
To evaluate the upper layers of \fapg{}, next-generation benchmarks must satisfy six criteria:
(1)~\emph{Minimal-pair commitment outcomes}: pairs of episodes sharing identical recorded Facts but differing in prior asserted Perspectives or active Goals require different gold decisions, directly measuring \emph{authored-state lift}.
(2)~\emph{Enforced context resets}: working memory is wiped between episodes so only the persistent store carries state across sessions.
(3)~\emph{Authoring-source controls}: compare scripted versus agent-written Perspectives and Goals so benchmarks separate store utility from LLM write quality.
(4)~\emph{Equal realized-token edge ablations and scale sweeps}: ablate $\replaces$, $\origins$, $\refs$, $\guided$, and $\motivated$ at matched \emph{realized} prompt tokens (avoiding unequal slot fill such as $24.01$ vs.\ $26$), while sweeping history length past flat top-$k$ capacity.
(5)~\emph{Controlled retraction ablations}: score semantic sibling leakage with a no-retraction baseline, a non-cascade ablation, per-probe handle logging, and cross-family judges.
(6)~\emph{Protocol reporting discipline}: fix reader, prompt, and cross-family judges across arms, report both micro and macro accuracy, and use clustered inference whenever questions share conversations.

\section{Related Work}
\label{sec:related}

Long-horizon agent memory designs span three broad approaches: \emph{extractive-rewrite}, \emph{file/paged-context}, and \emph{ground-truth-preserving/graph} architectures.
Extractive-rewrite pipelines such as Mem0 \citep{chhikara2025mem0} and Mastra Observational Memory \citep{mastra2026om} distill dialogue through LLM extraction into compact memory statements or observation logs; MemOS \citep{li2025memos} proposes an operating-system abstraction spanning plaintext, activation, and parameter memory.
File- and paging-based systems such as MemGPT/Letta \citep{packer2023memgpt,letta2025blog} manage explicit working-context transfers over external files (showing that a plain filesystem baseline reaches $74.0\%$ on LoCoMo under \texttt{gpt-4o-mini}).
Graph- and reflection-oriented systems preserve or link raw episodes beneath derived layers: Generative Agents \citep{park2023generative} constructs hierarchical reflection trees over an observation stream; Zep \citep{rasmussen2025zep} links raw dialogue episodes to a bi-temporal knowledge graph; MemMachine \citep{wang2026memmachine} explicitly targets ground-truth preservation; A-MEM \citep{xu2025amem} maintains evolving contextual notes and Zettelkasten-style links; and Hindsight \citep{latimer2025hindsight} separates retention, recall, and reflection (alongside commercial memory systems with published vendor evaluations such as Supermemory, Honcho, and Emergence AI; \citealp{supermemory2026lme,supermemory2026locomo,honcho2026evals,emergence2025rag}).
\proxiima{} belongs to the ground-truth-preserving family and contributes write-enforced type separation where Perspectives and Goals form a bidirectional asserted-state loop ($\guided$ and $\motivated$) sealed off from epistemic derivations ($\origins$), paired with an equal-budget empirical audit of its lower layers.

Our negative index-only finding connects directly to hierarchical retrieval literature.
In \citet{wu2024longmemeval}'s own LongMemEval study, indexing raw sessions with extracted \emph{fact-level keys} improved recall over raw turns; similarly, hierarchical summarization (RAPTOR; \citealp{sarthi2024raptor}) and community-level global sensemaking over large corpora (GraphRAG; \citealp{edge2024graphrag}) report gains where multi-level summaries serve as direct context or global indexes.
Our null result does not contradict those studies; rather, it isolates two decisive design variables: our Abstractions operated at coarse \emph{session} granularity rather than atomic fact keys, and our adapter expanded origins in walk order without query reranking or direct text exposure.
On evaluation and foundations, we build on LongMemEval \citep{wu2024longmemeval}, LoCoMo \citep{maharana2024locomo}, BEMULA \citep{xie2026bemula}, and long-context degradation analyses \citep{liu2024lost}, while aligning \fapg{}'s typed storage invariants with W3C PROV-DM provenance relations \citep{moreau2013prov}, CoALA's memory taxonomy \citep{sumers2024coala}, and BDI's separation of beliefs and committed goals \citep{rao1995bdi}.

\section{Limitations, Disclosures, and Conclusion}
\label{sec:conclusion}

\paragraph{Scope Boundaries and Threats to Validity.}
Six methodological boundaries define the exact scope of our empirical claims:
(1)~\emph{Upper-layer synthesis and asserted state}: this study deliberately isolated strictly verbatim Fact retrieval and a single index-only Abstraction mode (Perspective retrieval disabled, summary text withheld); token-matched direct-exposure Abstractions and end-to-end evaluation of Perspectives and Goals are the focus of our follow-up study.
(2)~\emph{Within-harness evaluation design}: we evaluated \proxiima{} via controlled within-harness ablations rather than re-running third-party extraction pipelines (Mem0, Zep, Hindsight) under our harness, so we report controlled architectural comparisons rather than cross-system rankings.
(3)~\emph{LoCoMo full-context pairing and metric sensitivity}: full-context controls ran under Haiku~5.5 only and pair Mem0's full-context prompt on full transcripts against Mem0's memory prompt on retrieved turns rehydrated by \texttt{dia\_id}; the $+8.51$-point LLM-judge gain reflects that combined pipeline rather than turn selection or immutability in isolation, reverses sign on pre-specified lexical overlap metrics due to Haiku's $2.36\times$ answer-length shift across prompts (Appendix Table~\ref{tab:locomo-cats}), and was not paired against a Sonnet full-context arm.
(4)~\emph{Exposure, clustering, and judge calibration}: prior pilot and tuning exposure is logged in Table~\ref{tab:timeline} (precluding a strict unseen claim on LongMemEval-S), LoCoMo questions cluster across 10 conversations (addressed via conversation-level permutation checks alongside item-level tests), the 20 paired contrasts carry no multiplicity correction, the secondary judge (\texttt{claude-haiku-5-5}) shares the Anthropic family with both readers, and dual-judge agreement ($\kappa=0.69$--$0.86$) has no human calibration subset.
(5)~\emph{Archival retraction run}: BEMULA lite ($31$ encountered, $1$ skipped unmapped target, $30$ scored, $21$ pre-forget eligible) establishes an insufficiency boundary for structural cascade alone, while establishing provenance \emph{necessity} requires a rerun with per-probe handle IDs, a no-retraction baseline, a non-cascade ablation, and cross-family judges (both archival judges were Anthropic models).
(6)~\emph{Storage conformance vs.\ end-to-end utility}: \proxiima{}'s Lean~4 specification and Rust/PostgreSQL stateful invariant oracle verify write-time storage rules rather than downstream decision quality, and opposing-holder Perspective readback (I3) awaits an end-to-end agent evaluation witness.

\paragraph{Conflict-of-Interest, Use of AI Systems, and Artifact Availability.}
The author developed \proxiima{} and conducted this study at Aquilo, where he is a co-founder and chief technology officer (CTO).
To mitigate confirmation bias, QA and embedding protocols were pre-specified in repository commits prior to full runs, all scores and paired contrasts were independently recomputed from saved raw outputs via deterministic verifiers ($16{,}860/16{,}860$ reader-prompt hashes verified), a cross-family primary judge plus a secondary judge scored all 15 QA runs (BEMULA used same-family Anthropic judges), negative and failed pre-specified findings are reported prominently, and the full dataset, code invariants, and manuscript underwent independent read-only adversarial verification.
\emph{Use of AI systems:} language models served explicitly in four roles: as evaluated readers (\texttt{claude-haiku-5-5}, \texttt{claude-sonnet-5-5}), as automated judges (\texttt{codex:gpt-6.2-astra@low}, \texttt{claude-haiku-5-5}, and \texttt{claude-sonnet-5-5} on BEMULA), as independent read-only code/numerical and narrative peer reviewers (separate model instances across distinct families), and for drafting and verification assistance under author supervision.
\emph{Artifacts and deployment setting.} We evaluated the \engineSource{\proxiima{} storage engine at revision~\texttt{41d1adb80}}. Its open-source repository includes the Lean~4 specification and the Rust/PostgreSQL invariant oracle.
We also use the runtime in multi-agent engineering workflows at Aquilo, the setting for our follow-up study of the upper layers.

Proxiima Bench v0.1.0 is available at \url{https://github.com/Aquilo-Solution-S/proxiima-bench/tree/v0.1.0}.
The tagged revision (\href{https://github.com/Aquilo-Solution-S/proxiima-bench/commit/f99f223235158e7fae3790ac649be5b626b315af}{\texttt{f99f223}}) includes the evaluation harness, curated protocols, per-question scores and judge verdicts, retrieval and embedding records, and the reference manifest.
The scripts recompute the paired comparisons and regenerate all six figures.
Raw LoCoMo answer hypotheses remain local to respect LoCoMo's CC BY-NC 4.0 license given our commercial affiliation (69 hypotheses across eight arms quoted complete 60+-character source turns verbatim); the published records support recalculation of aggregate results without re-running inference or judging. Re-scoring individual answers from text requires a fresh run.

\paragraph{Conclusion.}
Giving a language agent durable continuity beyond a single attention window starts with an accurate, inspectable record.
We introduced the \fapg{} provenance-typed memory model, formalized its five write-enforced storage invariants in Lean~4 alongside the open-source \proxiima{} Rust engine, and showed through a controlled measurement audit that individual protocol choices move scores by $2.0$--$8.6$ points each (and metric choice alone can reverse rankings), demonstrating why $10$--$30$-point spreads across unaligned reports cannot be attributed to memory architecture.
Across 15 pre-specified, dual-judged QA runs, an append-only verbatim Fact store proved both lightweight and reader-portable: on LoCoMo under Haiku~5.5, our 20-turn verbatim retrieval pipeline beat the full captioned-transcript baseline by $8.51$ points under the Codex judge while cutting prompt size $18\times$ ($2{,}274$ vs.\ $40{,}620$ mean tokens, $p_{\mathrm{conv}}=0.0039$); and upgrading solely the reader over frozen Facts lifted accuracy to $92.80\%$ on LongMemEval-S and $87.66\%$ on LoCoMo at $k=26$ with zero re-ingestion and $\$0$ write-side consolidation spend.
Just as importantly, equal-budget controls showed that offline session Abstractions used solely as a provenance pointer index failed their pre-specified superiority criterion while adding consolidation cost and $2.70\times$--$2.80\times$ retrieval latency, and BEMULA lite retraction established that lineage cascading provides a deterministic structural floor ($165/165$ listed descendants removed) that still leaves $23$--$28/69$ semantic disclosures, consistent with unlinked siblings requiring a semantic cleaning pass.
We recommend starting with verbatim Facts and measuring what each additional layer contributes at a matched retrieval budget.
We have yet to test whether an agent can build summaries from an existing Fact store without re-ingesting the original logs.
Our follow-up study will examine whether direct access to summaries, attributed Perspectives, and active Goals improves decisions after a context reset.

An agent can remember every instruction a person ever gave and still act on a commitment that person has outgrown.
The challenge for continuity is to preserve the reasons for an earlier commitment while recognizing when it no longer governs the next decision.

{\sloppy
\bibliographystyle{plainnat}
\bibliography{references}
}

\clearpage
\appendix

\section{Claim-Status Ledger, Paired Contrasts, and Experimental Breakdowns}
\label{app:runs}

Table~\ref{tab:claim-status} consolidates the pre-specified standing of every empirical claim and architectural boundary in Sections~\ref{sec:audit}--\ref{sec:results}, and Table~\ref{tab:registered-contrasts} reports all 20 pre-specified and key paired QA contrasts with discordant counts, bootstrap confidence intervals, exact McNemar $p$-values, and LoCoMo conversation-clustered permutation tests.
Table~\ref{tab:full-ledger} documents all 15 verified QA runs, including malformed judge counts, Cohen's $\kappa$, mean prompt tokens, online low-concurrency ($c=6$) versus batch high-concurrency ($c=64$) retrieval latencies, and interactive answer p50s.
Tables~\ref{tab:lme-types} and~\ref{tab:locomo-cats} report full per-type and per-category breakdowns across both judges, Table~\ref{tab:cross-reader} details all six cross-reader Sonnet-versus-Haiku paired contrasts, and Table~\ref{tab:protocol-stats} consolidates offline consolidation counts and spend, retrieval-adapter parameters, batch execution settings, operational boundary disclosures, and item-level audit IDs from Sections~\ref{sec:protocol}--\ref{sec:results}.

\begin{table}[H]
\centering
\caption{\textbf{Summary of pre-specified hypotheses and empirical findings ledger.} Every empirical claim in Sections~\ref{sec:audit}--\ref{sec:results} is mapped to its pre-specified outcome and engineering standing; upper-layer components outside passive QA are marked for our follow-up study.}
\label{tab:claim-status}
\scriptsize
\setlength{\tabcolsep}{4.5pt}
\begin{tabularx}{\linewidth}{@{} >{\raggedright\arraybackslash}p{3.45cm} >{\raggedright\arraybackslash}X >{\raggedright\arraybackslash}p{2.55cm} @{}}
\toprule
\textbf{Area / Hypothesis} & \textbf{Measured Result (Codex Primary Judge Unless Noted)} & \textbf{Standing} \\
\midrule
Measurement validity (RQ1) & Judge swap shifts $2.0$--$8.4$\,pts; reader upgrade $+2.4$--$8.6$\,pts; $|\text{Macro}-\text{Micro}|$ $0.1$--$8.1$\,pts (30 pairs); $k$: $20{\to}50$ $+2.1$--$3.5$\,pts; captions $+2.86$\,pts ($p_{\mathrm{conv}}=0.055$); lexical metrics reverse LoCoMo Haiku sign; passive QA omits $P$/$G$ & \textbf{Supported} \\
Selection pipeline vs.\ full context (RQ2, \texttt{H-LoCoMo-1}) & LoCoMo Haiku $k=20$: $+8.51$\,pts LLM-judged ($p_{\mathrm{conv}}=0.0039$, $17.9\times$ fewer tokens; lexical F1/BLEU reverse sign under $2.36\times$ longer Haiku replies); descriptive split $+15.98$\,pts complete ($1{,}133$), $-12.29$\,pts complement ($407$) & \textbf{Supported (LLM-judged Haiku)} \\
Audited single-session preservation (\texttt{H-LME-1}) & Zero audited failures from missing stored detail across 126 pre-specified atomic LME single-session Qs on either reader (excluding 30 \texttt{SS-Pref}; 8 non-answer rounds $>19{,}500$-char write cap) & \textbf{Supported} \\
Reader portability on frozen Facts (RQ2) & Haiku$\to$Sonnet on identical Facts: $+2.4$--$4.8$\,pts Codex ($+2.7$--$8.6$\,pts Haiku); LME $k=26$ $92.80\%$ micro ($93.81\%$ macro); LoCoMo $87.66\%$ (not comparable across protocols) & \textbf{Supported} \\
Pre-specified LME primary contrast (RQ3) & \faparm{} vs.\ \rawk{20}, Haiku reader, strict $n=339$: $299/339$ vs.\ $294/339$, $+1.47$\,pts $[-1.18,+4.13]$, $p=0.4049$ & \textbf{Superiority not established} \\
Index-only Abstractions vs.\ equal $k=26$ (\texttt{H-LME-2}, \texttt{H-LoCoMo-2}) & LME evidence ties $409/438$ ($7$ vs.\ $7$, $p=1.00$); LoCoMo Cat~1 $112/282$ vs.\ $113/282$ ($p=1.00$, $26.00/26$ slots); Haiku LME multi-session $-7.52$\,pts ($p=0.021$); failed pre-spec superiority rule & \textbf{No lift (index-only)} \\
Knowledge-update $\ge$ overall (\texttt{H-LME-3}) & $89.7\%$--$92.3\%$ ($70$--$72/78$) across all 6 LME runs; passes all 3 Haiku arms \& Sonnet \faparm{}; below Sonnet overall on raw $k=20$ ($-0.17$/$-0.74$\,pts, 1 item) \& $k=26$ ($-3.06$/$-2.82$\,pts) & \textbf{90--92\%; below Sonnet overall} \\
Provenance retraction boundary (RQ4) & BEMULA lite ($31$ encountered, $1$ skipped, $30$ scored, $21$ eligible): $165/165$ listed descendants \& $36/36$ echoes retracted; $69/69$ substring-clean; $28/69$ (Haiku) / $23/69$ (Sonnet) explicit disclosures ($+1$ malf.) & \textbf{Floor confirmed; semantic gap} \\
Perspectives \& Goals end-to-end & Formally specified and storage-enforced (Lean~4 + Rust/PG oracle); Perspective retrieval disabled or outside scope in passive QA & \textbf{Specified; Follow-up} \\
\bottomrule
\end{tabularx}
\end{table}

\begin{table}[H]
\centering
\caption{\textbf{Pre-specified and key paired QA contrasts across LongMemEval-S and LoCoMo.} Differences ($\Delta$) are left minus right in percentage points with 95\% question-bootstrap CIs ($10{,}000$ resamples over sorted IDs, seed~26) and exact two-sided McNemar $p$. LoCoMo rows report post-hoc exact 10-conversation sign-flip $p_{\mathrm{conv}}$ (minimum $2/1{,}024=0.00195$) for every contrast.}
\label{tab:registered-contrasts}
\scriptsize
\setlength{\tabcolsep}{2.8pt}
\begin{tabular}{@{}l l r r r r r@{}}
\toprule
\textbf{Contrast (Left vs.\ Right)} & \textbf{Cohort / Judge} & \textbf{L/R} & \textbf{Disc.} & \textbf{$\Delta$ [95\% CI] (pts)} & \textbf{$p_{\mathrm{McN}}$} & \textbf{$p_{\mathrm{conv}}$} \\
\midrule
\multicolumn{7}{@{}l}{\textit{Panel A: LongMemEval-S 500 (pre-specified primary contrast \& equal-budget index-only Abstraction test)}} \\
\faparm{} vs.\ \rawk{20} (\textbf{Primary}) & Strict ($339$), H/Codex & 299/294 & 14:9 & $+1.47$ $[-1.18,+4.13]$ & $0.4049$ & --- \\
\faparm{} vs.\ \rawk{20} (unequal) & Evid.\ ($438$), retr. & 409/399 & 10:0 & $+2.28$ $[+0.91,+3.88]$ & $0.0020$ & --- \\
\faparm{} vs.\ \rawk{26} (\texttt{H-LME-2}) & Evid.\ ($438$), retr. & 409/409 & 7:7 & $0.00$ $[-1.60,+1.60]$ & $1.0000$ & --- \\
\faparm{} vs.\ \rawk{26} (equal max) & Multi-S ($133$), H/Codex & 106/116 & 3:13 & $-7.52$ $[-13.53,-2.26]$ & $0.0213$ & --- \\
\faparm{} vs.\ \rawk{26} (equal max) & All ($500$), H/Codex & 435/445 & 18:28 & $-2.00$ $[-4.60,+0.60]$ & $0.1839$ & --- \\
\faparm{} vs.\ \rawk{26} (equal max) & All ($500$), H/Haiku & 413/407 & 35:29 & $+1.20$ $[-1.80,+4.40]$ & $0.5323$ & --- \\
\faparm{} vs.\ \rawk{26} (equal max) & All ($500$), S/Codex & 459/464 & 10:15 & $-1.00$ $[-3.00,+1.00]$ & $0.4244$ & --- \\
\faparm{} vs.\ \rawk{26} (equal max) & All ($500$), S/Haiku & 447/450 & 17:20 & $-0.60$ $[-3.00,+1.80]$ & $0.7428$ & --- \\
\faparm{} vs.\ \rawk{26} (equal max) & Strict ($339$), S/Codex & 316/315 & 9:8 & $+0.29$ $[-2.06,+2.65]$ & $1.0000$ & --- \\
\midrule
\multicolumn{7}{@{}l}{\textit{Panel B: LoCoMo 1,540 (selection pipeline vs.\ full context \& equal-budget index-only Abstraction test)}} \\
\rawk{20} vs.\ \texttt{fullctx-captions} & All ($1{,}540$), H/Codex & 1287/1156 & 262:131 & $+8.51$ $[+5.97,+11.04]$ & $3.6{\times}10^{-11}$ & $0.0039$ \\
\rawk{20} vs.\ \texttt{fullctx-captions} & All ($1{,}540$), H/Haiku & 1188/1027 & 316:155 & $+10.45$ $[+7.66,+13.18]$ & $9.7{\times}10^{-14}$ & $0.0020$ \\
\rawk{20} vs.\ \texttt{fullctx-captions} (\texttt{H-LoCoMo-1}) & Compl.\ ($1{,}133$), H/Codex & 1042/861 & 218:37 & $+15.98$ $[+13.42,+18.53]$ & $2.1{\times}10^{-32}$ & $0.0020$ \\
\rawk{20} vs.\ \texttt{fullctx-captions} & Incompl.\ ($407$), H/Codex & 245/295 & 44:94 & $-12.29$ $[-17.69,-6.63]$ & $2.5{\times}10^{-5}$ & $0.0039$ \\
\faparm{} vs.\ \rawk{26} (\texttt{H-LoCoMo-2}) & Cat~1 Evid.\ ($282$), retr. & 112/113 & 11:12 & $-0.35$ $[-3.55,+2.84]$ & $1.0000$ & $1.0000$ \\
\faparm{} vs.\ \rawk{26} & All ($1{,}540$), H/Codex & 1297/1302 & 50:55 & $-0.32$ $[-1.62,+1.04]$ & $0.6965$ & $0.7578$ \\
\faparm{} vs.\ \rawk{26} & All ($1{,}540$), H/Haiku & 1211/1199 & 82:70 & $+0.78$ $[-0.78,+2.40]$ & $0.3723$ & $0.2480$ \\
\faparm{} vs.\ \rawk{26} & All ($1{,}540$), S/Codex & 1339/1350 & 43:54 & $-0.71$ $[-1.95,+0.52]$ & $0.3099$ & $0.2500$ \\
\faparm{} vs.\ \rawk{26} & All ($1{,}540$), S/Haiku & 1252/1267 & 57:72 & $-0.97$ $[-2.40,+0.52]$ & $0.2176$ & $0.3184$ \\
\rawk{26} vs.\ \rawk{20} & All ($1{,}540$), S/Codex & 1350/1324 & 55:29 & $+1.69$ $[+0.52,+2.86]$ & $0.0060$ & $0.0273$ \\
\rawk{26} vs.\ \rawk{20} & All ($1{,}540$), S/Haiku & 1267/1235 & 83:51 & $+2.08$ $[+0.58,+3.57]$ & $0.0072$ & $0.0625$ \\
\bottomrule
\end{tabular}
\end{table}

\begin{table}[H]
\centering
\caption{\textbf{Complete 15-run verification ledger.} Primary judge (\texttt{codex:gpt-6.2-astra@low}) had $0$ malformed verdicts on every run. ``e2e'' denotes end-to-end retrieval latency including Abstraction search and origin lineage walk. Interactive answer latency is omitted for Sonnet Message Batches; Sonnet retrieval p50s reflect local contention at \texttt{-{}-case-concurrency 64} (\texttt{547--644\,ms} on LME raw, \texttt{2,321\,ms} on LME \faparm{}; \texttt{435--492\,ms} on LoCoMo raw, \texttt{2,602\,ms} on LoCoMo \faparm{}).}
\label{tab:full-ledger}
\scriptsize
\setlength{\tabcolsep}{3.2pt}
\begin{tabular}{@{}l l r r r r r r l@{}}
\toprule
\textbf{Run} & \textbf{Reader} & \textbf{Codex Mic/Mac} & \textbf{Haiku Mic/Mac} & \textbf{$\kappa$} & \textbf{Malf.\ (P/S)} & \textbf{Tok.} & \textbf{Retr.\ p50} & \textbf{Ans.\ p50} \\
\midrule
LME \rawk{20} & Haiku & 86.40 / 88.63 & 81.20 / 81.32 & 0.786 & 0 / 1 & 15{,}793 & 60.7\,ms ($c{=}6$) & 1.34\,s \\
LME \rawk{26} & Haiku & 89.00 / 90.57 & 81.40 / 81.07 & 0.692 & 0 / 1 & 20{,}281 & 47.7\,ms ($c{=}6$) & 1.41\,s \\
LME \faparm{} & Haiku & 87.00 / 87.94 & 82.60 / 82.97 & 0.790 & 0 / 1 & 19{,}110 & 128.8\,ms (e2e) & 1.39\,s \\
LME \rawk{20} & Sonnet & 91.20 / 92.78 & 89.20 / 90.27 & 0.864 & 0 / 0 & 15{,}793 & batch ($c{=}64$) & --- \\
LME \rawk{26} & Sonnet & 92.80 / 93.81 & 90.00 / 90.73 & 0.797 & 0 / 0 & 20{,}281 & batch ($c{=}64$) & --- \\
LME \faparm{} & Sonnet & 91.80 / 92.82 & 89.40 / 90.85 & 0.799 & 0 / 1 & 19{,}110 & batch ($c{=}64$) & --- \\
\midrule
LoCoMo \texttt{fullctx-text} & Haiku & 72.21 / 67.09 & 64.87 / 57.81 & 0.799 & 0 / 1 & 37{,}853 & --- & 1.19\,s \\
LoCoMo \texttt{fullctx-captions} & Haiku & 75.06 / 68.36 & 66.69 / 58.58 & 0.777 & 0 / 0 & 40{,}620 & --- & 1.24\,s \\
LoCoMo \rawk{20} & Haiku & 83.57 / 78.63 & 77.14 / 70.56 & 0.764 & 0 / 1 & 2{,}274 & 44.3\,ms ($c{=}6$) & 0.92\,s \\
LoCoMo \rawk{26} & Haiku & 84.55 / 78.51 & 77.86 / 70.35 & 0.763 & 0 / 1 & 2{,}735 & 44.0\,ms ($c{=}6$) & 0.90\,s \\
LoCoMo \faparm{} & Haiku & 84.22 / 78.50 & 78.64 / 71.45 & 0.775 & 0 / 2 & 2{,}773 & 123.1\,ms (e2e) & 0.92\,s \\
LoCoMo \rawk{50} & Haiku & 85.71 / 80.03 & 80.65 / 73.11 & 0.774 & 0 / 0 & 4{,}546 & 43.9\,ms ($c{=}6$) & 0.91\,s \\
LoCoMo \rawk{20} & Sonnet & 85.97 / 82.33 & 80.19 / 74.79 & 0.770 & 0 / 1 & 2{,}276 & batch ($c{=}64$) & --- \\
LoCoMo \rawk{26} & Sonnet & 87.66 / 83.78 & 82.27 / 77.20 & 0.750 & 0 / 0 & 2{,}737 & batch ($c{=}64$) & --- \\
LoCoMo \faparm{} & Sonnet & 86.95 / 82.89 & 81.30 / 76.01 & 0.756 & 0 / 0 & 2{,}774 & batch ($c{=}64$) & --- \\
\bottomrule
\end{tabular}
\end{table}

\begin{table}[H]
\centering
\caption{\textbf{LongMemEval-S 500 per-type accuracy (\%, Codex primary / Haiku secondary) and abstention accuracy ($n=30$, Codex).}}
\label{tab:lme-types}
\scriptsize
\setlength{\tabcolsep}{3.1pt}
\begin{tabular}{@{}l r r r r r r r@{}}
\toprule
\textbf{Arm (Reader)} & \textbf{SS-Asst (56)} & \textbf{SS-User (70)} & \textbf{SS-Pref (30)} & \textbf{Know-Upd (78)} & \textbf{Multi-S (133)} & \textbf{Temp (133)} & \textbf{Abst.\ (30)} \\
\midrule
\rawk{20} (Haiku) & 98.21 / 94.64 & 95.71 / 95.71 & 86.67 / 60.00 & 91.03 / 87.18 & 80.45 / 75.19 & 79.70 / 75.19 & 90.00 \\
\rawk{26} (Haiku) & 98.21 / 92.86 & 98.57 / 94.29 & 86.67 / 60.00 & 92.31 / 85.90 & 87.22 / 78.95 & 80.45 / 74.44 & 93.33 \\
\faparm{} (Haiku) & 98.21 / 94.64 & 94.29 / 95.71 & 80.00 / 66.67 & 89.74 / 85.90 & 79.70 / 72.93 & 85.71 / 81.95 & 90.00 \\
\rawk{20} (Sonnet) & 100.0 / 100.0 & 97.14 / 94.29 & 93.33 / 86.67 & 91.03 / 88.46 & 87.97 / 86.47 & 87.22 / 85.71 & 90.00 \\
\rawk{26} (Sonnet) & 100.0 / 98.21 & 98.57 / 97.14 & 93.33 / 86.67 & 89.74 / 87.18 & 90.98 / 87.22 & 90.23 / 87.97 & 93.33 \\
\faparm{} (Sonnet) & 100.0 / 98.21 & 97.14 / 95.71 & 90.00 / 90.00 & 92.31 / 89.74 & 88.72 / 84.96 & 88.72 / 86.47 & 86.67 \\
\bottomrule
\end{tabular}
\end{table}

\begin{table}[H]
\centering
\caption{\textbf{LoCoMo 1,540 per-category LLM-judge accuracy (\%, Codex primary / Haiku secondary) and pre-specified overall lexical overlap metrics (\%).} Macro $J$ is the unweighted mean of the four category judge accuracies. Under Haiku~5.5, Mem0's memory prompt produces $2.36\times$ longer replies than its full-context prompt ($29.07$ vs.\ $12.32$ mean words), reversing lexical F1/BLEU-1 relative to both LLM judges; terse Sonnet~5.5 replies ($15.94$--$16.39$ mean words) win on both judges and all three lexical metrics.}
\label{tab:locomo-cats}
\scriptsize
\setlength{\tabcolsep}{2.2pt}
\begin{tabular}{@{}l r r r r r r r r r@{}}
\toprule
\textbf{Arm (Reader)} & \textbf{Cat 1 (282)} & \textbf{Cat 2 (321)} & \textbf{Cat 3 (96)} & \textbf{Cat 4 (841)} & \textbf{Micro $J$} & \textbf{Macro $J$} & \textbf{Mem0 F1} & \textbf{BLEU-1} & \textbf{LoCoMo F1} \\
\midrule
\texttt{fullctx-text} (Haiku) & 77.66 / 60.64 & 63.55 / 57.01 & 51.04 / 41.67 & 76.10 / 71.94 & 72.21 / 64.87 & 67.09 / 57.81 & 38.98 & 29.74 & 41.16 \\
\texttt{fullctx-captions} (Haiku) & 80.50 / 59.93 & 63.24 / 57.32 & 48.96 / 41.67 & 80.74 / 75.39 & 75.06 / 66.69 & 68.36 / 58.58 & 40.91 & 31.27 & 42.96 \\
\rawk{20} (Haiku) & 80.50 / 62.77 & 79.13 / 76.95 & 66.67 / 58.33 & 88.23 / 84.19 & 83.57 / 77.14 & 78.63 / 70.56 & 32.79 & 24.34 & 35.36 \\
\rawk{26} (Haiku) & 81.21 / 64.54 & 80.69 / 77.57 & 62.50 / 54.17 & 89.66 / 85.14 & 84.55 / 77.86 & 78.51 / 70.35 & 33.43 & 25.12 & 36.61 \\
\faparm{} (Haiku) & 82.62 / 66.67 & 80.06 / 80.06 & 62.50 / 54.17 & 88.82 / 84.90 & 84.22 / 78.64 & 78.50 / 71.45 & 33.03 & 24.74 & 36.47 \\
\rawk{50} (Haiku) & 85.11 / 73.40 & 82.87 / 79.13 & 62.50 / 53.12 & 89.66 / 86.80 & 85.71 / 80.65 & 80.03 / 73.11 & 34.96 & 26.23 & 37.70 \\
\rawk{20} (Sonnet) & 84.04 / 67.73 & 83.18 / 81.00 & 72.92 / 64.58 & 89.18 / 85.85 & 85.97 / 80.19 & 82.33 / 74.79 & 44.47 & 36.64 & 47.24 \\
\rawk{26} (Sonnet) & 86.17 / 73.40 & 83.80 / 82.87 & 73.96 / 65.62 & 91.20 / 86.92 & 87.66 / 82.27 & 83.78 / 77.20 & 44.74 & 36.95 & 47.95 \\
\faparm{} (Sonnet) & 85.82 / 70.92 & 83.49 / 80.69 & 71.88 / 65.62 & 90.37 / 86.80 & 86.95 / 81.30 & 82.89 / 76.01 & 44.98 & 36.76 & 47.69 \\
\bottomrule
\end{tabular}
\end{table}

\begin{table}[H]
\centering
\caption{\textbf{Cross-reader paired gains (Sonnet~5.5 minus Haiku~5.5 over identical retrieved Facts).} All six LoCoMo contrasts remain significant ($p_{\mathrm{conv}}\le 0.0078$) under exact 10-conversation sign-flip permutation tests.}
\label{tab:cross-reader}
\scriptsize
\setlength{\tabcolsep}{4pt}
\begin{tabular}{@{}l l r r r r r@{}}
\toprule
\textbf{Benchmark / Arm} & \textbf{Judge} & \textbf{Sonnet : Haiku} & \textbf{$\Delta$ (pts)} & \textbf{95\% CI (pts)} & \textbf{$p_{\mathrm{McN}}$} & \textbf{$p_{\mathrm{conv}}$} \\
\midrule
LME \rawk{20} & Codex / Haiku & 33:9 / 53:13 & $+4.80$ / $+8.00$ & $[+2.4,+7.4]$ / $[+5.0,+11.2]$ & $2.7{\times}10^{-4}$ / $7.2{\times}10^{-7}$ & --- \\
LME \rawk{26} & Codex / Haiku & 29:10 / 58:15 & $+3.80$ / $+8.60$ & $[+1.4,+6.4]$ / $[+5.4,+12.0]$ & $3.4{\times}10^{-3}$ / $4.1{\times}10^{-7}$ & --- \\
LME \faparm{} & Codex / Haiku & 31:7 / 49:15 & $+4.80$ / $+6.80$ & $[+2.4,+7.2]$ / $[+3.8,+10.0]$ & $1.2{\times}10^{-4}$ / $2.4{\times}10^{-5}$ & --- \\
\midrule
LoCoMo \rawk{20} & Codex / Haiku & 70:33 / 99:52 & $+2.40$ / $+3.05$ & $[+1.1,+3.7]$ / $[+1.5,+4.6]$ & $3.4{\times}10^{-4}$ / $1.6{\times}10^{-4}$ & $.0078$ / $.0020$ \\
LoCoMo \rawk{26} & Codex / Haiku & 74:26 / 125:57 & $+3.12$ / $+4.42$ & $[+1.9,+4.4]$ / $[+2.7,+6.1]$ & $1.7{\times}10^{-6}$ / $5.1{\times}10^{-7}$ & $.0039$ / $.0020$ \\
LoCoMo \faparm{} & Codex / Haiku & 76:34 / 99:58 & $+2.73$ / $+2.66$ & $[+1.4,+4.1]$ / $[+1.1,+4.2]$ & $7.7{\times}10^{-5}$ / $1.3{\times}10^{-3}$ & $.0039$ / $.0039$ \\
\bottomrule
\end{tabular}
\end{table}

\begin{table}[H]
\centering
\caption{\textbf{Consolidation, retrieval-adapter, operational, and audit statistics (Sections~\ref{sec:protocol}--\ref{sec:results}).} Records exact offline consolidation counts and ledger spend, \faparm{} adapter settings and realized slot fill, execution concurrency/batching, operational boundary disclosures, and item-level audit IDs.}
\label{tab:protocol-stats}
\scriptsize
\setlength{\tabcolsep}{4.5pt}
\begin{tabularx}{\linewidth}{@{} >{\raggedright\arraybackslash}p{3.45cm} >{\raggedright\arraybackslash}X @{}}
\toprule
\textbf{Category / Parameter} & \textbf{Observed Value / Specification} \\
\midrule
LME offline consolidation (Haiku~5.5) & $27{,}962$ Abstractions ($27{,}462$ session-part across all session groups, of which $3{,}605$ split into multiple parts, plus $500$ case timelines) and $500$ unretrieved Perspectives; $28{,}709$ LLM calls ($0$ refused); est.\ Anthropic list-rate ledger spend $\$16.43$ ($\$16.429986$, including timelines and Perspectives). \\
\addlinespace[2pt]
LoCoMo offline consolidation (Haiku~5.5) & $282$ Abstractions and $10$ unretrieved Perspectives; $292$ LLM calls ($0$ refused); est.\ Anthropic list-rate ledger spend $\$0.11$ ($\$0.108956$). \\
\addlinespace[2pt]
\faparm{} origin-selection rule & Top-20 direct Facts plus up to $6$ live origin Facts from depth-1 \texttt{origin} ancestor walk (limit $50$) over top-3 matching Abstractions in lineage-walk order, skipping duplicates, non-Facts, and forgotten handles, without query reranking (max $26$ Facts). \\
\addlinespace[2pt]
Realized \faparm{} slot fill & LongMemEval-S: mean $24.01/26$ rounds ($298/500$ cases returned $<26$). LoCoMo: $26.00/26$ turns on all $1{,}540/1{,}540$ questions. \\
\addlinespace[2pt]
Execution concurrency \& batching & Haiku~5.5 online retrieval concurrency $c=6$; Sonnet~5.5 via Anthropic Message Batches ($50\%$ list discount) at retrieval concurrency $c=64$ over reused stores. \\
\addlinespace[2pt]
LoCoMo Sonnet batch deduplication & $11$ repeated \texttt{conv-48} question texts deduplicated into $1{,}529$ unique answer requests across $25$ batches per run ($4{,}587$ requests across $75$ batches, $0$ refusals). \\
\addlinespace[2pt]
LongMemEval-S length caps & Ingest: $8$ rounds exceeded $19{,}500$-char write cap ($0$ labeled answer rounds). Read: $8{,}000$-char truncation shortened $41/50/41$ search hits across \texttt{raw}/\texttt{raw-k26}/\texttt{fap} ($0$ labeled answer rounds). \\
\addlinespace[2pt]
Sonnet API safeguard refusal & One single-session item (\texttt{ec81a493}, labeled hit at zero-based rank $0$, $0$, and $19$ in chronologically sorted \texttt{fap}) triggered an empty cyber-safeguard refusal (\texttt{stop\_reason: "refusal"}, $0$ output tokens) on all $3$ LME Sonnet runs; counted wrong without retry. \\
\addlinespace[2pt]
Harness retry disclosure & One initial \texttt{locomo-fap-sonnet} launch exited before submitting any API batch due to an MCP client session-eviction race at $c=64$; after adding a per-owner connection lock, the retry reused the same run name rather than minting a new name ($0$ prior spend or submissions). \\
\addlinespace[2pt]
Item-level audits \& sensitivity checks (Sec.~\ref{sec:results}) & LME \texttt{H-LME-1} Haiku \rawk{20} Codex misses: \texttt{5d3d2817} (missed top-20, recovered at $k=26$), \texttt{58ef2f1c}, \texttt{c14c00dd}, \texttt{1903aded} (untruncated evidence at rank 0--1). LME primary sensitivity (\faparm{} vs.\ \rawk{20}, excluding shared transcripts, $n=291$): $12{:}8$ discordant, $+1.37$\,pts $[-1.72,+4.47]$, $p=0.5034$; full strict evidence cohort ($n=301$): \faparm{} vs.\ \rawk{26} $282/301$ vs.\ $281/301$ ($p=1.00$), vs.\ \rawk{20} $274/301$ ($p=0.0078$). Haiku \texttt{multi-session} \rawk{26}-only wins ($13$): $3$ missed evidence (on \texttt{2ce6a0f2}, \texttt{gpt4\_59c863d7}, \faparm{} added $0$ origins), $6$ misaggregated with complete evidence, $1$ neither complete, $3$ abstention/unlabeled. BEMULA lite skipped unmapped implicit target: \texttt{profile-0010:inst0} ($31\to 30$ scored $\to 21$ eligible); malformed judge probe (both judges): \texttt{profile-0056:inst0:efficacy:1}. \\
\bottomrule
\end{tabularx}
\end{table}

\section{Published Evaluation Protocol Heterogeneity}
\label{app:audit}

Table~\ref{tab:vendor-audit} summarizes representative published LongMemEval-S and LoCoMo evaluation setups (accessed December 5, 2026) to illustrate how widely answer readers, LLM judges, context budgets, and aggregation rules vary across the literature; none of these figures are rank-comparable across papers or against our controlled runs.

\begin{table}[H]
\centering
\caption{\textbf{Representative published LongMemEval-S and LoCoMo evaluation protocols.} Listed strictly to illustrate protocol heterogeneity (readers, judges, aggregation rules, and context budgets), never for cross-paper ranking.}
\label{tab:vendor-audit}
\scriptsize
\setlength{\tabcolsep}{3.0pt}
\begin{tabularx}{\linewidth}{@{}l l r l l X@{}}
\toprule
\textbf{Benchmark} & \textbf{System} & \textbf{Score} & \textbf{Reader} & \textbf{Judge} & \textbf{Protocol Note / Source} \\
\midrule
LME-S & Full history & 60.6 & GPT-4o & \texttt{gpt-4o-08-06} & Authors' full-history baseline \citep{wu2024longmemeval} \\
LME-S & Zep & 71.2 / 90.2 & \texttt{4o} / \texttt{gpt-5.4} & unspec.\ / \texttt{5.4} CoT & 19-pt difference across 2025/2026 evaluations \citep{rasmussen2025zep,zep2026benchmarks} \\
LME-S & Mastra OM & 94.87 (93.6) & \texttt{gpt-5-mini} & GPT-4o & Unweighted macro ($468/500=93.6$ micro) \citep{mastra2026om} \\
LME-S & Supermemory & 94.0 & Sonnet 5.5 & \texttt{gpt-4o-08-06} & $5{,}012$ ctx tok; search p50 488\,ms \citep{supermemory2026lme} \\
LME-S & MemMachine v0.2 & 93.0 & \texttt{gpt-5-mini} & unspecified & Reported as ``Ablation best'' \citep{wang2026memmachine} \\
LME-S & Hindsight & 91.4 & Gemini 3 Pro & GPT-OSS-120b & arXiv preprint evaluation \citep{latimer2025hindsight} \\
LME-S & Honcho & 90.4 & Haiku 4.5 & unspecified & Vendor evaluation report \citep{honcho2026evals} \\
\midrule
LoCoMo & Full ctx (Mem0) & 72.90 & \texttt{gpt-4o-mini} & \texttt{4o-mini} & $26{,}031$ tok; total p50 9.87\,s \citep{chhikara2025mem0} \\
LoCoMo & Mem0 / +Graph & 66.88 / 68.44 & \texttt{gpt-4o-mini} & \texttt{4o-mini} & Original arXiv evaluation \citep{chhikara2025mem0} \\
LoCoMo & Zep & 94.7 & \texttt{gpt-5.4} & \texttt{5.4} CoT & Updated vendor benchmark suite \citep{zep2026benchmarks} \\
LoCoMo & Supermemory & 93.0 (92.6) & Sonnet 5.5 & \texttt{gpt-4o-mini} & $4{,}760$ tok; tuned vs.\ untuned prompt \citep{supermemory2026locomo} \\
LoCoMo & Letta (files) & 74.0 & \texttt{gpt-4o-mini} & unspecified & Plain filesystem baseline \citep{letta2025blog} \\
\bottomrule
\end{tabularx}
\end{table}

\clearpage
\section{Cross-Lingual Embedding Geometry and Vector Quantization at Scale}
\label{app:embeddings}

\begin{figure}[H]
  \centering
  \vspace{-4pt}
  \includegraphics[width=0.86\linewidth]{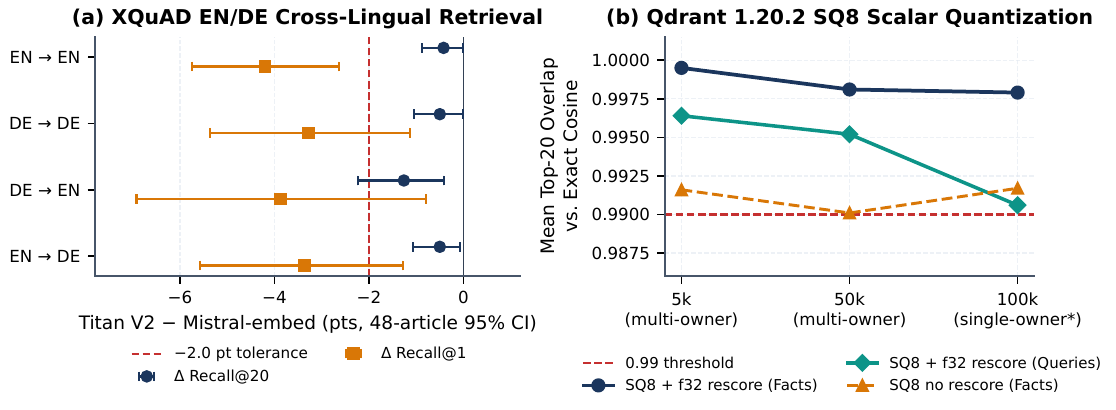}
  \caption{\textbf{Cross-lingual retrieval and scalar quantization verification (Appendix~\ref{app:embeddings}).} \textbf{(a)}~XQuAD EN/DE paired differences (Titan~V2 minus \texttt{mistral-embed}, 48-article 95\% bootstrap CIs): $R@20$ holds within the $-2.0$\,pt margin in three directions and is undecided on DE$\to$EN, whereas $R@1$ trails by $3.3$--$4.2$\,pts. \textbf{(b)}~Qdrant 1.20.2 SQ8 + float32 rescore maintains $>0.99$ mean top-20 overlap against exact cosine up to 100k facts/owner (*single-owner mixed-corpus layout at 100k).}
  \label{fig:appendix-embeddings}
\end{figure}

To evaluate whether \proxiima{}'s dense retrieval substrate sustains recall across languages and scalar-quantized indices, we conducted an independent verification of \texttt{amazon.titan-embed-text-v2:0} (1024-d, measured on our \texttt{eu-west-1} vector cache) against \texttt{mistral-embed} across three controlled checks (Figure~\ref{fig:appendix-embeddings}, Table~\ref{tab:embeddings}):
{\small
\begin{enumerate}[itemsep=1.5pt,topsep=3pt]
  \item \textbf{Single-turn dense recall (LongMemEval-S 100, exact cosine over float32 vectors / float64 accumulation):} Across $94$ eligible queries for \texttt{turn\_any@20} and $87$ for \texttt{turn\_complete@20}, Titan~V2 achieves \texttt{turn\_any@20}\,$=0.9894$ ($93/94$, $+0.0106$ vs.\ same-scorer \texttt{mistral-embed} at $0.9787$) and identical \texttt{turn\_complete@20}\,$=0.8506$ ($74/87$), while trailing on top-10 ranking quality (\texttt{ndcg\_turn@10}: $0.6942$ vs.\ $0.7270$, $-0.0327$; \texttt{mrr\_turn@10}: $0.6321$ vs.\ $0.6649$, $-0.0328$; differences computed before rounding).
  \item \textbf{Scalar quantization fidelity (Qdrant 1.20.2 SQ8 + float32 rescore vs.\ exact cosine):} Across $1{,}000$ held-out Fact queries and $500$ real LongMemEval-S question queries (zero synthetic padding, zero duplicate date clones), SQ8+rescore exceeds $0.99$ mean top-20 overlap at $5\text{k}$ ($0.9995$ Facts / $0.9964$ queries) and $50\text{k}$ ($0.9981$ / $0.9952$) in a disjoint multi-owner 55k collection, and at $100\text{k}$ ($0.9979$ / $0.9906$) in a separate single-owner mixed-corpus collection ($95{,}074$ distinct LongMemEval-S rounds + $4{,}926$ distinct LoCoMo turns). Across $5\text{k}/50\text{k}/100\text{k}$, SQ8+rescore outperformed unrescored SQ8 on both Facts ($0.9916 / 0.9901 / 0.9917$) and question queries ($0.9856 / 0.9848 / 0.9831$) and approached exact search ($1.0000$).
  \item \textbf{German and cross-lingual EN/DE retrieval (XQuAD, $n=1{,}190$ across 48 Wikipedia articles; \citealp{artetxe2020xquad}):} The $-0.02$ tolerance margin was pre-specified, whereas \emph{both} the 10{,}000-resample 48-article bootstrap and the three-way decision rule (holds / undecided / misses relative to $-0.02$) were fixed after inspecting Titan point estimates. Under that rule, Titan~V2 holds within $-0.02$ of \texttt{mistral-embed} at $R@20$ in three of four directions (EN$\to$EN, DE$\to$DE, EN$\to$DE) and is \textbf{undecided on DE$\to$EN} ($-0.0126\,[-0.0224,-0.0042]$ straddles the $-0.02$ margin; within Titan, DE$\to$EN vs.\ EN$\to$EN is also undecided at $-0.0118\,[-0.0205,-0.0047]$). Across the four directions, Titan trails Mistral by $3.3$--$4.2$\,pts at $R@1$ ($2.1$--$3.1$\,pts at nDCG@10), while Mistral drops slightly \emph{more} in German relative to English at $R@1$ (DE$\to$DE $-0.0546$, DE$\to$EN $-0.0723$) than Titan (DE$\to$DE $-0.0454\,[-0.0648,-0.0269]$ miss; DE$\to$EN $-0.0689\,[-0.0918,-0.0483]$ miss; DE$\to$EN MRR@10 $-0.0522\,[-0.0693,-0.0369]$ miss). On a 480-paragraph mixed-language diagnostic, Titan returns the German translation first on $75.63\%$ of DE$\to$EN queries. Separately, a single-vector cross-region identity probe between \texttt{eu-west-1} and \texttt{eu-north-1} returned \texttt{bit\_identical=false} ($\max|\Delta|=0.001345$, cosine $0.99992981$); downstream retrieval sensitivity to cross-region differences was not measured.
\end{enumerate}
}

\begin{table}[H]
\centering
\vspace{-4pt}
\caption{\textbf{XQuAD EN/DE cross-lingual retrieval ($n=1{,}190$, 48 Wikipedia articles, exact cosine over float32 / float64 accumulation).} Contrasts use a 10{,}000-resample 48-article bootstrap against a pre-specified $-0.02$ tolerance margin (resampling and three-way rule fixed post-hoc; differences computed before rounding).}
\label{tab:embeddings}
\scriptsize
\setlength{\tabcolsep}{3.8pt}
\begin{tabular}{@{}l r r r r l@{}}
\toprule
\textbf{Direction} & \textbf{Mistral R@1 / R@20} & \textbf{Titan R@1 / R@20} & \textbf{$\Delta$ R@1 [95\% CI]} & \textbf{$\Delta$ R@20 [95\% CI]} & \textbf{R@20 Verdict ($-0.02$)} \\
\midrule
EN $\to$ EN & 0.9437 / 0.9992 & 0.9017 / 0.9950 & $-0.0420$ $[-0.0574,-0.0264]$ & $-0.0042$ $[-0.0088,+0.0000]$ & Holds \\
DE $\to$ DE & 0.8891 / 0.9966 & 0.8563 / 0.9916 & $-0.0328$ $[-0.0536,-0.0114]$ & $-0.0050$ $[-0.0105,+0.0000]$ & Holds \\
DE $\to$ EN & 0.8714 / 0.9958 & 0.8328 / 0.9832 & $-0.0387$ $[-0.0692,-0.0079]$ & $-0.0126$ $[-0.0224,-0.0042]$ & \textbf{Undecided} \\
EN $\to$ DE & 0.8950 / 0.9983 & 0.8613 / 0.9933 & $-0.0336$ $[-0.0557,-0.0128]$ & $-0.0050$ $[-0.0106,-0.0008]$ & Holds \\
\bottomrule
\end{tabular}
\end{table}

\end{document}